\documentclass[10pt,a4paper,logo]{paper}

\usepackage[all]{hypcap}

\usepackage[authoryear, round]{natbib}

\usepackage{nicefrac}       % compact symbols for 1/2, etc.
\usepackage{multirow}
\usepackage{algorithm}               % appendix: Algorithm 1
\usepackage[noend]{algpseudocode}    % appendix: Algorithm 1
\usepackage{cuted}                   % appendix: full-width strip for Algorithm 1
\usepackage{cleveref}
\usepackage{dsfont}
\usepackage{makecell}
\usepackage{subcaption}
\usepackage{bbm}
\usepackage{wrapfig}
\usepackage{mathtools,xparse}
\usepackage{array}
\usepackage{scalerel}
\usepackage{tablefootnote}
\usepackage{tocloft}
\usepackage{adjustbox}
\usepackage{setspace}
\usepackage[most,skins,theorems]{tcolorbox}

\newtcolorbox{promptbox}{
  colback=gray!5,
  colframe=gray!70,
  boxrule=0.8pt,
  arc=2mm,
  left=10pt,
  right=10pt,
  top=10pt,
  bottom=10pt,
  width=\linewidth,
  fontupper=\ttfamily\footnotesize,
  enhanced,
}

\newboolean{showsection}
\setboolean{showsection}{true}
\makeatletter
\@namedef{ver@everyshi.sty}{}
\makeatother

\definecolor{custom_green}{rgb}{0.0, 0.5, 0.0}
\definecolor{custom_red}{rgb}{1.0, 0.01, 0.24}
\definecolor{custom_blue}{HTML}{C9DAF7}
\definecolor{custom_purple}{HTML}{D9D1E9}
\definecolor{title_blue}{HTML}{204899}
\definecolor{cite_blue}{HTML}{044dc1}
\definecolor{cite_purple}{HTML}{7406a7}

\hypersetup{
    colorlinks = true,
    citecolor = {cite_blue},
    linkcolor = {cite_purple},
    urlcolor = {cite_purple},
}

\definecolor{blanchedalmond}{rgb}{1.0, 0.92, 0.8}
\definecolor{carmine}{rgb}{0.59, 0.0, 0.09}
\definecolor{lightblue}{rgb}{0.22,0.45,0.70}%

\renewcommand{\mathbf}{\boldsymbol}

\makeatletter
\def\Ddots{\mathinner{\mkern1mu\raise\p@
\vbox{\kern7\p@\hbox{.}}\mkern2mu
\raise4\p@\hbox{.}\mkern2mu\raise7\p@\hbox{.}\mkern1mu}}
\makeatother

\numberwithin{equation}{section}

\definecolor{amaranth}{rgb}{0.9, 0.17, 0.31}
\definecolor{antiquebrass}{rgb}{0.8, 0.58, 0.46}
\definecolor{antiquefuchsia}{rgb}{0.57, 0.36, 0.51}
\definecolor{chromeyellow}{rgb}{0.31, 0.47, 0.26}

\newcommand{\1}{\mathds 1}

\usepackage{amsmath,amsfonts,bm}

\def\eqref#1{equation~\ref{#1}}
\def\1{\bm{1}}

\DeclareMathAlphabet{\mathsfit}{\encodingdefault}{\sfdefault}{m}{sl}
\SetMathAlphabet{\mathsfit}{bold}{\encodingdefault}{\sfdefault}{bx}{n}

\makeatletter
\def\mathcolor#1#{\@mathcolor{#1}}
\def\@mathcolor#1#2#3{%
  \protect\leavevmode
  \begingroup
    \color#1{#2}#3%
  \endgroup
}
\makeatother

\Crefformat{equation}{#2Eq.\;(#1)#3}
\Crefformat{figure}{#2Figure #1#3}
\Crefformat{assumption}{#2Assumption #1#3}
\Crefname{assumption}{Assumption}{Assumptions}
\crefname{section}{Section}{Sections}
\crefname{appendix}{Section}{Sections}
\crefname{subappendix}{Section}{Sections}

\usepackage{crossreftools}
\makeatletter
\renewcommand\footnoterule{%
  \kern 15\p@
  \hrule \@width 2in \kern 2.6\p@
  \vspace{4pt}
}
\makeatother

\title{The Geometry of Identity: Geometry-Anchored Instance Segmentation for Every Gaussian}

\reportnumber{}

\author[1,\footnotesize{\textbf{*}}]{Jinwoo Lee}
\author[1,\footnotesize{\textbf{*}}]{Suin Lee}
\author[1,\footnotesize{$\dagger$}]{Hyunjung Shim}

\affil[1]{KAIST AI}

\newcommand{\authoremails}{
    \email{bestgenius10@kaist.ac.kr},
    \email{suinlee@kaist.ac.kr},
    \email{kateshim@kaist.ac.kr}
}

\begin{abstract}
3D Gaussian Splatting delivers real-time, high-fidelity view synthesis but lacks explicit object-level decomposition, limiting its use in interactive applications requiring object manipulation. Existing methods address this by attaching learnable identity features to Gaussians and optimizing them through rendered 2D masks. However, this rendering-based formulation ties object identity to image-space supervision rather than complete 3D object structure, leaving occluded, partially visible and interior Gaussians poorly constrained. We introduce GAIN-GS (Geometry-Anchored INstance segmentation for Gaussian Splatting), a framework that reformulates 3D instance segmentation as a direct, in-scene Gaussian classification problem. First, a median-depth pixel-to-Gaussian correspondence anchors 2D mask evidence to the object surface. Second, the explicit Gaussians serve as cross-view anchors that align inconsistent mask identities and accumulate multi-view support into per-Gaussian labels. Finally, an in-scene classifier infers consistent identities for under constrained Gaussians. To directly evaluate 3D volumetric completeness, we score instance identities at the Gaussian level rather than only through rendered masks. Across challenging benchmarks, our method achieves superior per-Gaussian classification while also improving conventional mIoU and Panoptic Quality.
\end{abstract}

\let\cite\citep
\providecommand{\shortcite}[1]{\citeyearpar{#1}}

\begin{document}

\maketitle
% ================= Teaser Figure =================
\vspace{4pt}

\noindent
\begin{minipage}{\textwidth}
    \centering
    \includegraphics[width=1.0\linewidth]
        {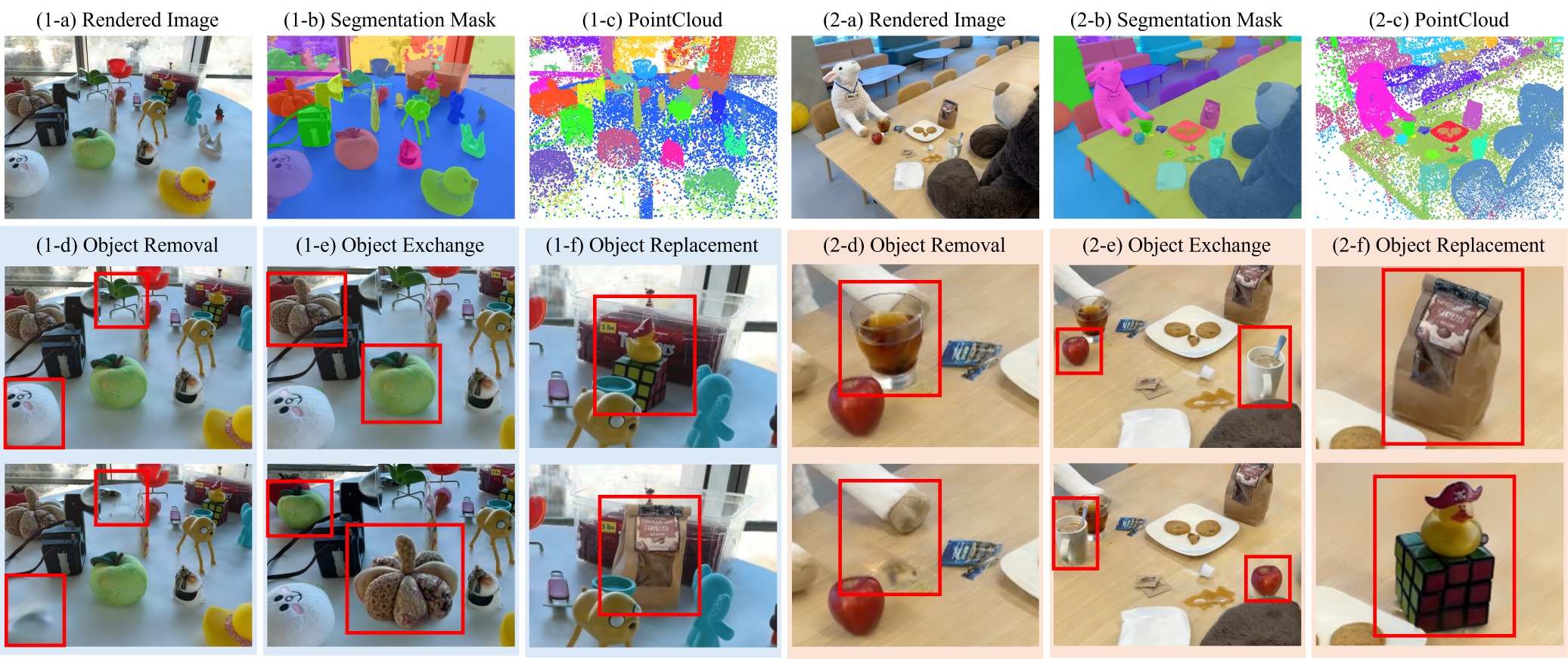}

    \captionof{figure}{\textbf{Instance-level Interaction.}
    We visualize (a) rendered images, (b) segmentation masks,
    (c) per-Gaussian point-cloud labels, and object-aware editing
    results such as (d) removal, (e) exchange, and (f) replacement.
    Each editing example shows the scene before and after
    manipulation from top to bottom.
    Clean object-level editing requires coherent labels over
    all Gaussians of an object, including visible, occluded,
    and interior regions.
    Otherwise, residual artifacts remain after interaction.}
    \label{fig:application}
\end{minipage}

\vspace{8pt}

\twocolumn
\section{Introduction}
\label{sec:introduction}
Interactive applications built on reconstructed 3D scenes, such as robotics, AR/VR, and scene editing, fundamentally rely on instance-level scene understanding, as they remove, relocate, and extract individual object instances. 
Such instance-level interaction requires a \emph{complete} identity assignment over an object's primitives (see Fig.~\ref{fig:application}), not only in its visible regions but also in its interior and occluded parts, since any primitive left behind appears as an artifact once the object is manipulated.
3D Gaussian Splatting (3DGS)~\cite{kerbl20233d,cheng2024gaussianpro,huang20242d,yu2024mip,lu2024scaffold}, now a leading representation for real-time view synthesis, is a natural substrate for this interaction, as its explicit Gaussian primitives can be directly grouped, edited, and re-rendered. 
Yet standard Gaussians encode only appearance and geometry, with no notion of which primitives jointly constitute an instance.

A growing line of work~\cite{lan20242d,ye2024gaussian,cen2025segment,zhu2025rethinking,sharafeldin2026semantic} therefore lifts 2D segmentation masks into 3D by attaching learnable features to each Gaussian, supervising their alpha composited renderings with multi-view masks, and clustering the result into object identities. 
However, these approaches optimize and evaluate for \emph{rendered 2D segmentation}, not for the complete object-aware per-primitive structure needed for reliable manipulation: correctness is measured on visible pixels, while the identities of interior and occluded primitives are left unexamined. This 2D-centric paradigm introduces three critical challenges.

\begin{figure}[t]
  \centering
  \includegraphics[width=\linewidth]{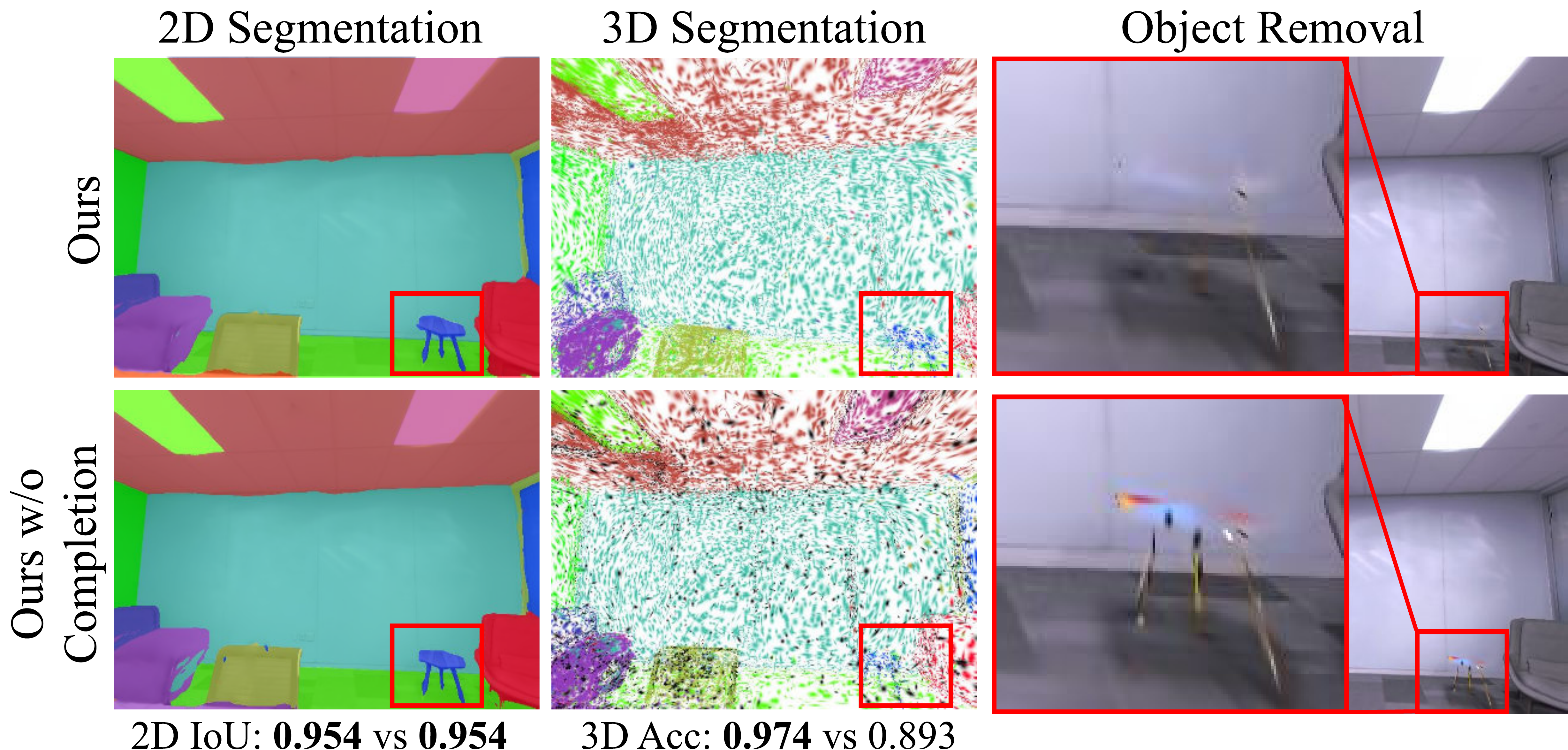}
\caption{\textbf{Why 3D Gaussian-level evaluation is needed.}
Rendered mask mIoU can conceal per-Gaussian identity errors that direct 3D evaluation and object removal expose.}
  \label{fig:limit2d}
\end{figure}

\textbf{(C1) Visibility-biased lifting and evaluation mismatch.}
Rendering weights encode photometric contribution rather than geometric correspondence, a known obstacle in Gaussian surface reconstruction~\cite{
guedon2024sugar,
chen2024pgsr,
yu2024gaussian,
turkulainen2025dn,
zhang2026rade}.
In segmentation lifting, this discrepancy causes label leakage to irrelevant Gaussians while leaving internal and occluded ones under-constrained, preventing complete 3D volumetric segmentation.
As Fig.~\ref{fig:limit2d} shows, conventional rendered mask evaluation can assign nearly identical mIoU to labelings that differ sharply in per-Gaussian accuracy and leave residual artifacts after object removal.
\textbf{(C2) Error accumulation from blending and clustering:}
Alpha compositing blends feature signals from different objects into intermediate vectors that correspond to no actual object~\cite{kobayashi2022decomposing,zhou2024feature,qin2024langsplat}, propagating corrupted supervision to individual Gaussians.
Subsequent clustering of such features for instance recovery compounds this error, leading to under-segmentation, blurred boundaries, and fragmented instance IDs, failures visible even in the rendered 2D masks these methods are optimized for.

\textbf{(C3) Multi-view mask inconsistency:}
2D masks independently generated per-view~\cite{kirillov2023segment} have inconsistent instance indices, ambiguous boundaries, and unstable object hypotheses. 
Tracker-based reconciliation~\cite{
cheng2022xmem,
yang2021associating,
cheng2024putting,
zhao2025sam2object} often introduces association errors that rendered supervision propagates into the Gaussian identity field.

To overcome these fundamental limitations, our key idea is to reformulate 3D segmentation into a two-stage paradigm: \emph{identity acquisition} and \emph{identity completion}. 
Given a Gaussian reconstruction, mask evidence cannot reach every primitive: occluded and interior Gaussians are insufficiently observed from any view, so conventional lifting assigns them erroneous or ambiguous identities.
The most reliable remaining cue for such \emph{query Gaussians} is scene geometry, since an object is a spatially coherent region bounded by its own surface, and a Gaussian's identity is therefore predictable from where it lies. 
We exploit this by treating identity completion as in-scene classification: \emph{seed Gaussians}, whose identities are grounded by reliable multi-view evidence, supervise a compact MLP that learns a geometry-to-identity mapping and infers the identities of the queries. 

We instantiate this formulation as \textbf{GAIN-GS}, a precision-first lifting and completion pipeline operating natively in a discrete per-Gaussian identity space, avoiding continuous feature interpolation and post-hoc clustering~\textbf{(C2)}. 
First, \emph{geometry-guided pixel-to-Gaussian correspondence} uses rendered depth to anchor 2D mask observation to the object location, eliminating the visibility-biased label leakage in \textbf{(C1)}.
Second, \emph{evidence-guided lifting} uses the current Gaussian identities as a cross-view prior to align view-dependent mask IDs \textbf{(C3)} and accumulate their support across views, committing identities only to sufficiently supported Gaussians as seeds while isolating uncertain ones as queries.
Finally, \emph{in-scene identity completion} applies the seed-supervised MLP to convert seed precision into full Gaussian coverage, targeting weakly supported queries, most notably in occluded and interior regions.

Our method achieves the best mIoU on object-centric segmentation, the highest mean $\mathrm{PQ}^{\mathrm{scene}}$ on panoptic segmentation, and the best per-Gaussian accuracy, mIoU, and PQ on Replica. 
Crucially, identity completion yields substantial gains in the direct 3D metrics while changing rendered view scores only marginally, revealing improvements in the underlying identity field that conventional evaluation largely conceals.

Our main contributions are summarized as follows:
\begin{itemize}
    \item We formulate \emph{in-scene Gaussian identity completion}, in which reliable, view-supported seed Gaussians supervise identities for weakly supported query Gaussians.

    \item We instantiate this formulation with a precision-first pipeline combining depth-anchored surface correspondence, evidence-guided cross-view identity lifting, and a scene-specific completion model.

    \item We evaluate identity completion directly at the Gaussian level with instance metrics, reporting state-of-the-art per-Gaussian classification while remaining best under conventional 2D metrics.

\end{itemize}
\section{Related Work}
\label{sec:related_work}
\subsection{3D Gaussian Splatting}
Neural radiance fields enable high-quality novel-view synthesis
with continuous implicit representations~\citep{mildenhall2021nerf,
chen2022tensorf,muller2022instant,liu2020neural,barron2022mip},
whereas 3D Gaussian Splatting (3DGS) combines explicit anisotropic
primitives with differentiable real-time
rasterization~\citep{kerbl20233d}.
A 3DGS scene is represented as a set of Gaussian primitives
\begin{equation}
\mathcal{G}_i =\left\{
\mathbf{x}_i, 
\mathbf{R}_i,
\mathbf{s}_i,
o_i,
\mathbf{c}_i
\right\},
\label{eq:gaussian_primitive}
\end{equation}
where $\mathbf{x}_i \in \mathbb{R}^3$ is the center,
$\mathbf{R}_i \in \mathrm{SO}(3)$ the rotation,
$\mathbf{s}_i \in \mathbb{R}^3$ the anisotropic scale,
$o_i \in [0,1]$ the opacity, and $\mathbf{c}_i$ the
view-dependent color.
Follow-up work improves density control, geometry, antialiasing, and
efficiency~\citep{zhang2024pixel,cheng2024gaussianpro,
huang20242d,yu2024mip,lu2024scaffold}.
RaDe-GS~\citep{zhang2026rade} derives a closed form depth for each Gaussian along camera rays via rasterization and aggregates these into a median depth map that accounts for translucency, enabling accurate surface reconstruction.
We repurpose median depth as a surface anchor for pixel-to-Gaussian correspondence.

\subsection{3D Scene Segmentation}
\label{sec:related_seg} Following neural-field lifting~\citep{siddiqui2023panoptic, bhalgat2023contrastive,kundu2022panoptic,wang2022dm}, a major line of work attaches semantic features or identity encodings to Gaussians and optimizes them through rendered supervision~\citep{ying2024omniseg3d, cen2025segment,zhu2025rethinking,dhiman2026unic,wang2025plgs, zhang2025labelgs,sharafeldin2026semantic}.
Our method follows this mask-lifting line~\citep{sharafeldin2026semantic} but replaces rendered feature supervision with direct categorical labeling of the primitives themselves.

Cross-view mask inconsistency has been addressed using video
trackers~\citep{cheng2023tracking,ye2024gaussian, sharafeldin2026semantic}, 3D-aware memory banks~\citep{lyu2024gaga}, and per-view Gaussian evidence~\citep{shen2025trace3d}. 
All of which introduce an association mechanism external to or alongside the scene representation. 
We instead use the shared 3D Gaussians themselves as the cross-view prior, so identities are aligned directly on the representation that all views observe.

Beyond rendered supervision, categorical identities have been assigned more directly through globally optimized labels~\citep{shen2024flashsplat}, mask fusion on fixed reconstructions~\citep{chacko2025lifting}, graph-based propagation~\citep{jain2024gaussiancut}, one-hot object anchors~\citep{zhu2025objectgs}, or boundary-adjusted Gaussian support~\citep{mazzucchelli2026bea}, and refined with spatial priors~\citep{li2024gradiseg,zhang2025infogs} or scene-specific neural fields that predict continuous semantic or language features from Gaussian geometry and appearance~\citep{yang2026nrgs, li2026opengaff}.
In contrast, we use in-scene information for a categorical prediction task: reliable Gaussians define identity seeds, a scene-specific classifier predicts the identities of query Gaussians that lifting cannot confidently assign, and completion is evaluated directly on the primitive identities rather than through rendered views.
\begin{figure*}[!htbp]
  \centering
  \includegraphics[width=1.0\linewidth]{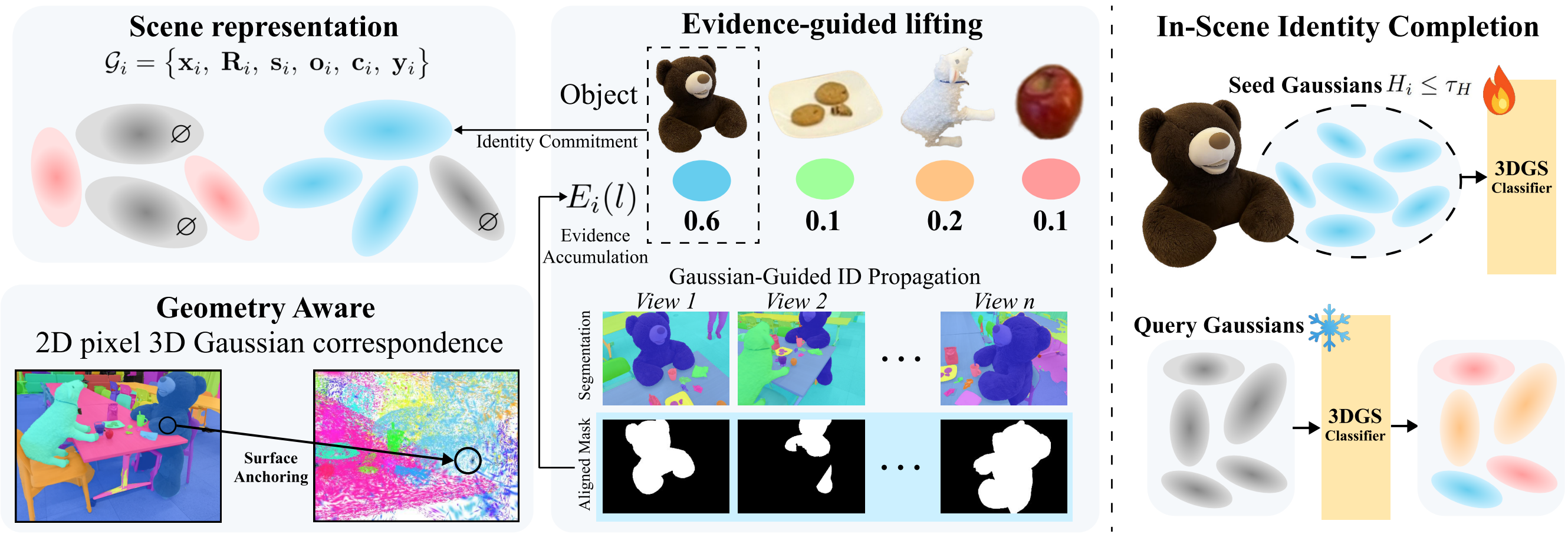}
    \caption{\textbf{Method overview.}
    Our pipeline lifts noisy multi-view 2D masks into a discrete per-Gaussian instance labeling in four stages.
    \textbf{(i)~Scene representation}~(Sec.~\ref{method:id}): each Gaussian carries an integer identity, avoiding feature blending and clustering.
    \textbf{(ii)~Geometry-guided correspondence}~(Sec.~\ref{method:mapping}): rendered depth anchors each pixel's mask to a thin shell of surface Gaussians.
    \textbf{(iii)~Evidence-guided lifting}~(Sec.~\ref{method:lifting}): rendering current labels back into each view aligns its raw mask, and accumulated multi-view evidence $E_i(l)$ commits identities to sufficiently supported Gaussians as seeds.
    \textbf{(iv)~In-scene identity completion}~(Sec.~\ref{method:completion}): a seed-supervised per-scene classifier predicts identities for query Gaussians.}
  \label{fig:main}
\end{figure*}
\section{Method}
\label{sec:method}
Given a reconstructed 3DGS scene $\{\mathcal{G}_i\}_{i=1}^{N}$ with Eq.~\eqref{eq:gaussian_primitive} and a set of calibrated views $\mathcal{V}$ with associated 2D instance masks $\{M_v\}_{v\in\mathcal{V}}$, our goal is to assign a view-consistent, discrete instance identity $y_i$ to each Gaussian primitive. This scene-level instance grouping allows direct 3D object manipulation, bypassing the need for view-dependent 2D mask rendering.

As shown in Fig.~\ref{fig:main}, our pipeline consists of four stages: (1) establishing a discretized identity representation (Sec.~\ref{method:id}), (2) constructing geometry-guided pixel-to-Gaussian correspondence to associate 2D mask pixels with 3D primitives (Sec.~\ref{method:mapping}), (3) performing evidence-guided lifting to resolve inconsistencies and producing a single discrete labeling (Sec.~\ref{method:lifting}), and (4) applying in-scene identity completion that leverages scene-specific geometric priors to infer labels for under-observed, the query Gaussians including occluded and interior primitives (Sec.~\ref{method:completion}).

\subsection{Scene Representation}
\label{method:id}
To eliminate cross-object feature blending in the rendered embedding space and bypass error-prone post-hoc clustering (\textbf{C2}), we model the instance identity as a \emph{discrete} attribute for each Gaussian. Specifically, we augment the standard Gaussian parameters with an integer instance label:
\begin{equation}
\begin{aligned}
\bar{\mathcal{G}}_i &= \bigl(\mathcal{G}_i, y_i\bigr), 
\quad y_i \in \{1,\dots,J\}\cup\{\varnothing\}.
\end{aligned}
\label{eq:discrete}
\end{equation}
Here, \(J\) denotes the total number of discovered instances in the scene, and \(\varnothing\) marks an unassigned state during lifting. The scene labeling \(Y=\bigl(y_i\bigr)_{i=1}^{N}\) is then directly available from the augmented Gaussians, requiring no feature decoding or post-hoc clustering. 

To project the discrete labels into a 2D view $v$, we accumulate, at every pixel $p$ of view $v$, the rendering weight of each identity and assign the pixel to the identity with the maximum accumulated weight,
\begin{align}
\mathbf{P}_v(p)[j]
&=\sum_{i\,:\,y_i=j}\omega_v^i(p),
\label{eq:render_id}\\
\tilde{M}_v(p)
&=\operatorname*{arg\,max}_{j}\ \mathbf{P}_v(p)[j],
\label{eq:render_map}
\end{align}
where $\omega_v^i(p)$ is the standard alpha-blending weight of Gaussian $i$ from 3DGS rasterization~\cite{kerbl20233d}. 
Since the weights of Gaussians carrying different identities are kept in separate entries of $\mathbf{P}_v(p)$, no intermediate value can arise. Cross-object blending is thus avoided by construction.

\subsection{Geometry-Guided 2D to 3D Correspondence}
\label{method:mapping}

A straightforward way to associate 2D pixels with Gaussians is to use the blending weights produced during Gaussian splatting.
However, as discussed in \textbf{C1}, these weights are optimized for photometric rendering, and a high-weight Gaussian need not lie on the actual 3D geometry that the pixel observes.

We therefore make the correspondence explicit and geometric. 
Median depth has proven effective for exactly this photometric to geometric mismatch in Gaussian-based surface reconstruction~\citep{zhang2026rade}. 
We bring it to segmentation lifting with a different role, using it not to render depth maps but to decide which Gaussians each 2D mask observation may label.
For each pixel we first select the \emph{surface anchor} $i^\ast_v(p)$, the index of the Gaussian whose ray-intersection depth $d_v^i(p)$ at pixel $p$ in view $v$ is closest to the median depth $\bar d_v(p)$,
\begin{equation}
i^\ast_v(p)=\operatorname*{arg\,min}_{i:\,\omega_v^i(p)>0}\left| d_v^i(p)-\bar{d}_v(p) \right|.
\label{eq:surface_anchor}
\end{equation}

Starting from the surface anchor \(i^\ast_v(p)\), we associate each pixel \(p\) with the anchor and the next \(K{-}1\) Gaussians in ascending-depth order, forming a thin surface shell \(\Omega_v(p)\). Only those in \(\Omega_v(p)\) are eligible to receive the label that the 2D mask assigns to \(p\), so mask information reaches the Gaussians near the observed surface rather than arbitrary primitives along the ray. We set \(K{=}7\) in all experiments (see the supplementary material for an ablation over K).

\subsection{Evidence-Guided Lifting Strategy}
\label{method:lifting}

Even with geometry-anchored correspondences from Sec.~\ref{method:mapping}, raw 2D masks cannot be lifted directly as their identities are mutually inconsistent across views \textbf{(C3)}. While off-the-shelf video trackers~\cite{cheng2023tracking} are commonly used to reconcile them, their association failures cause a single object to be lifted into 3D as multiple instances. We instead resolve the inconsistency through the shared 3D Gaussians themselves and lift the masks as per-Gaussian \emph{evidence}, which later grounds in-scene completion (Sec.~\ref{method:completion}).
Each epoch alternates two operations: \emph{Gaussian-guided ID propagation} aligns every view's raw mask to the identity space carried by the Gaussians, and \emph{evidence accumulation} counters the unreliability of any single mask by scoring each Gaussian against all aligned views, committing only well-supported identities while leaving weakly supported ones as queries.

\paragraph{Gaussian-Guided ID Propagation.}
\label{method:Propagation}
For each view \(v\), we render the current Gaussians into an instance map \(\tilde{M}_v\) through Eq.~\eqref{eq:render_map} and compare it with the raw mask \(M_v\).
Let \(R_v(k)=\{p:M_v(p)=k\}\) and \(\tilde{R}_v(j)=\{p:\tilde{M}_v(p)=j\}\) denote the pixel regions corresponding to raw index \(k\) and rendered identity \(j\), respectively.
For each raw region, we determine its corresponding scene-level identity by finding the rendered identity that maximizes spatial overlap in terms of Intersection-over-Union (IoU):
\begin{equation}
\phi_v(k)
=
\underset{j\in\{1,\ldots,J\}}{\arg\max}\;
\operatorname{IoU}\!\left(
R_v(k),\widetilde{R}_v(j)
\right).
\label{eq:realloc}
\end{equation}
Using this mapping, each pixel in raw mask is relabeled to its aligned identity via \(M_v'(p)=\phi_v\bigl(M_v(p)\bigr)\). Raw regions that exhibit no spatial overlap with any rendered identity ($\operatorname{IoU} = 0$) are registered as newly discovered object instances, thereby dynamically expanding the scene identity space.
The aligned mask \(M_v'\) is thus mapped directly into the canonical identity space carried by the 3D scene, successfully mitigating frame-to-frame index drift across arbitrary viewpoints. 

\paragraph{Evidence Accumulation.}
\label{method:accum}

With all masks aligned into a shared identity space, we accumulate on each Gaussian \(i\) a vector of evidence \(E_i(l)\) and commit the final label from this evidence. Each entry collects the total weight it receives from the pixels whose surface shell contains \(i\) and whose aligned label is \(l\):
\begin{equation}
\begin{aligned}
E_i(l)&=\sum_{v\in\mathcal{V}}\ \sum_{p\,:\,i\in\Omega_v(p)}
\omega_v^i(p)\,\mathbf{1}\bigl[M_v'(p)=l\bigr],\\
y_i&=
\begin{cases}
\displaystyle\operatorname*{arg\,max}_{l}\,E_i(l), & \textstyle\sum_{l}E_i(l)>0,\\[4pt]
\varnothing, & \text{otherwise},
\end{cases}
\end{aligned}
\label{eq:accum}
\end{equation}
where \(\omega_v^i(p)\) weights each vote by the contribution of Gaussian \(i\) to pixel \(p\) within its surface shell. Scoring every Gaussian against the entire view set at once aggregates the complete scene evidence and eliminates view-order dependence. Consequently, a Gaussian without sufficient evidence is left unassigned rather than guessed. 
Propagation and accumulation form one epoch, and we run seven epochs in total.
The identity space is bootstrapped from an initial view assignment, detailed in the supplementary material.
The committed identities constitute candidate \emph{seeds}, while Gaussians with weak or no evidence, most notably those in occluded regions and object interiors, remain unassigned as \emph{queries} and are completed in Sec.~\ref{method:completion}.

\subsection{In-Scene Gaussian Identity Completion}
\label{method:completion}
Achieving complete 3D scene understanding requires assigning identities not only to strongly visible primitives but also to unobserved, occluded, and interior Gaussians where 2D observations never penetrate. 
The explicit 3D geometry of a reconstructed scene provides a natural spatial prior for this task: since physical objects form spatially coherent regions bounded by their surfaces, a Gaussian's identity is inherently determined by its relative position within the surrounding structure. We leverage this geometric principle by treating identity completion as an in-scene classification problem. Specifically, the highly reliable \emph{seed Gaussians} established by lifting provide explicit spatial references, which we use to fit a scene-specific geometry-to-identity prior that infers the complete identity field over all under-constrained \emph{query Gaussians}.
\begin{figure*}[ht!]
  \centering
  \includegraphics[width=1.0\linewidth]{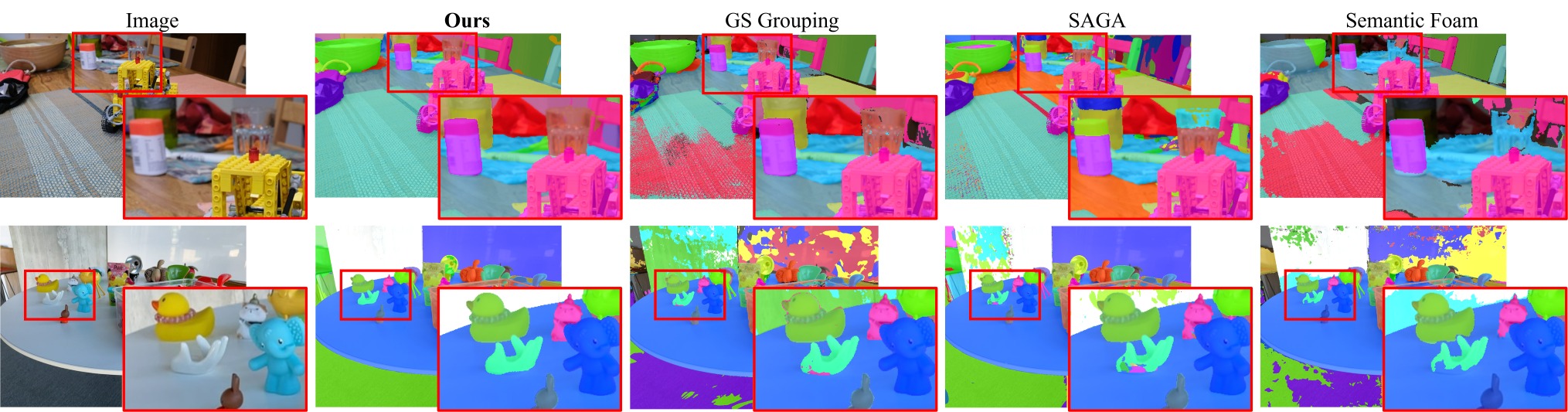}
\caption{\textbf{Qualitative results on segmentation} against Gaussian Grouping~\shortcite{ye2024gaussian}, SAGA~\shortcite{cen2025segment}, and SemanticFoam~\shortcite{sharafeldin2026semantic}.}  
\label{fig:quali_seg}
\end{figure*}
\paragraph{Entropy-based seed selection.}
Mask observations near object boundaries or under severe occlusion are often ambiguous, and directly adopting them as spatial references would corrupt the geometric prior.
Our completion framework is precision-first, prioritizing reliable references over surface coverage. 
We therefore filter out uncertain primitives by measuring the ambiguity of each Gaussian's multi-view evidence distribution \(p_i(j)\) with a normalized entropy \(H_i\),
\begin{equation}
\begin{aligned}
p_i(j) &=
\frac{E_i(j)}
{\sum_{j'=1}^{J}E_i(j')+\epsilon},\\
H_i &= -\frac{1}{\log J}
\sum_{j=1}^{J}p_i(j)\log\bigl(p_i(j)+\epsilon\bigr),
\end{aligned}
\label{eq:entropy}
\end{equation}
and demote ambiguous primitives to queries, retaining only decisive evidence as seeds,
\begin{equation}
y_i =
\begin{cases}
y_i, & H_i \le \tau_H,\\
\varnothing, & H_i > \tau_H.
\end{cases}
\label{eq:entropy_gate}
\end{equation}
We set \(\tau_H = 0.5\) in all experiments.
Note that this entropy gate evaluates the mutual agreement of independent multi-view evidence rather than the model's prediction confidence. The resulting seed and query sets are partitioned as: 
\begin{equation}
\mathcal{S}=\{i\mid y_i\neq\varnothing\},
\qquad
\mathcal{Q}=\{1,\dots,N\}\setminus\mathcal{S}.
\label{eq:seed_query}
\end{equation}

\paragraph{Per-scene identity classifier.}
To propagate seed identities across the entire scene volume, we train a compact scene-wide classifier \(f_\theta:\mathbb{R}^d\to\mathbb{R}^{J}\) that predicts each Gaussian's instance identity from its spatial position, with color as an auxiliary cue. For each Gaussian primitive, we normalize its center coordinates within the scene bounding box, apply a positional encoding, and concatenate its DC color coefficient, yielding the input representation $\mathbf{z}_i \in \mathbb{R}^d$.
The classifier, a lightweight MLP with eight hidden blocks, is fitted exclusively on the seed set $\mathcal{S}$ with a cross-entropy objective,
\begin{equation}
\theta^\star=\arg\min_\theta-\sum_{i\in\mathcal{S}}\log\frac{
\exp\bigl(f_\theta(\mathbf{z}_i)_{y_i}\bigr)}
{\sum_{j=1}^{J}\exp\bigl(f_\theta(\mathbf{z}_i)_j\bigr)},
\label{eq:train}
\end{equation}
Once trained, the classifier is applied to the query primitives to complete the scene labeling while strictly preserving the original seed identities:
\begin{equation}
y_i^\star=
\begin{cases}
y_i, & i\in\mathcal{S},\\[4pt]
\operatorname*{\arg\max}_{j} f_{\theta^\star}(\mathbf{z}_i)_j, &
i\in\mathcal{Q}.
\end{cases}
\label{eq:complete}
\end{equation}
Fitting a dedicated classifier per scene effectively learns a continuous, scene-wide spatial prior. By optimizing over the entire seed distribution simultaneously, \(f_{\theta^\star}\) interpolates and extrapolates spatial identities from the labeled visible regions through unobserved object interiors, assigning coherent instance labels to Gaussians that lie entirely beyond the reach of ray-based supervision.
% =====================================================================
% (A) MAIN, Sec. 4 Experimental Setup
%     - \input{table/ablation_mlp_gaussian} placed at the top of the section
%       (table* floats to the top of the next page; move it up if it lands
%        on the references page)
%     - "Why rendered metrics are insufficient" folded into the protocol paragraph
% =====================================================================
\begin{figure*}[t!]
  \centering
  \includegraphics[width=1.0\linewidth]{assets/Figure_app_v2.pdf}
\caption{\textbf{Application comparison} against Gaussian Grouping~\shortcite{ye2024gaussian}, SAGA~\shortcite{cen2025segment}, and SemanticFoam~\shortcite{sharafeldin2026semantic}.}  \label{fig:quali_seg_app}
\end{figure*}
\section{Experimental Setup}
\label{sec:experimental_setup}
\begin{table*}[t]
\centering
\small
\setlength{\tabcolsep}{8pt}
\begin{tabular}{@{}lrrr|ccc@{}}
\toprule
\multirow{2}{*}{\textbf{Scene}}
& \multirow{2}{*}{\textbf{\makecell{Total\\Gaussians}}}
& \multirow{2}{*}{\textbf{\makecell{Assigned before\\completion}}}
& \multirow{2}{*}{\textbf{\makecell{Completed\\($\Delta$ coverage)}}}
& \multicolumn{3}{c}{\textbf{Rendered 2D mIoU}} \\
\cmidrule(l){5-7}
& & &
& w/o comp. & w/ comp. & $\Delta$ (w/o $-$ w/) \\
\midrule
figurines & 2,860,002 &   962,046 & 1,897,956 ($+66.4$\,pp) & 0.83 & 0.84 & $-0.01$ \\
ramen     &   679,703 &   445,556 &   234,147 ($+34.5$\,pp) & 0.78 & 0.76 & $+0.02$ \\
teatime   & 2,610,326 & 1,091,494 & 1,518,832 ($+58.2$\,pp) & 0.82 & 0.84 & $-0.02$ \\
\midrule
garden    & 6,473,864 & 3,697,971 & 2,775,893 ($+42.9$\,pp) & 0.81   & 0.81 & $+0.00$ \\
bonsai    & 1,257,949 &   816,170 &   441,779 ($+35.1$\,pp) & 0.89 & 0.90 & $-0.01$ \\
room      & 2,030,771 &   789,913 & 1,240,858 ($+61.1$\,pp) & 0.88 & 0.87 & $+0.01$ \\
counter   & 1,142,773 &   764,633 &   378,140 ($+33.1$\,pp) & 0.79 & 0.78 & $+0.01$ \\
kitchen   & 1,709,886 & 1,183,773 &   526,113 ($+30.8$\,pp) & 0.90 & 0.92 & $-0.02$ \\
\bottomrule
\end{tabular}
\caption{\textbf{Identity completion coverage vs.\ rendered 2D mIoU.}
Completion assigns identities to the 31--66\% of Gaussians left
unlabeled by lifting (upper block: LERF-Mask; lower block:
Mip-NeRF360), yet shifts the rendered mIoU by at most $0.02$ in
either direction: the recovered query Gaussians are precisely those
that rendering-based metrics cannot see, which is why the effect of
completion appears only under the direct 3D protocol.}
\label{tab:identity_completion}
\end{table*}

\paragraph{Datasets.}
We evaluate under three settings. For \emph{object-centric segmentation}, we obtain 2D masks with SAM~\citep{kirillov2023segment} and evaluate on Mip-NeRF360~\citep{barron2022mip} and LERF-Masked~\citep{kerr2023lerf}, following the protocol of SemanticFoam~\citep{sharafeldin2026semantic}. For \emph{panoptic segmentation}, we use MessyRooms~\citep{bhalgat2023contrastive} (\emph{large corridor} and \emph{old room}). For \emph{per-Gaussian classification}, we use the annotated Replica dataset~\citep{straub2019replica}, whose per-face ground truth enables evaluation directly in 3D.
\paragraph{Baselines and evaluation protocol.}
For object-centric segmentation, we report mean Intersection over Union (mIoU) and mean Accuracy (mAcc) following the protocol of SemanticFoam~\citep{sharafeldin2026semantic}.
For panoptic segmentation on MessyRooms, we report \(\mathrm{PQ}^{\mathrm{scene}}\), a scene-level extension of Panoptic Quality (PQ)~\citep{kirillov2019panoptic}, following Contrastive-Lift~\citep{bhalgat2023contrastive}. Under each protocol, we compare against all reported baselines using identical scoring, and restrict comparison to methods with publicly available implementations.
Extended comparisons and protocol details are provided in the supplement.
\paragraph{3D Gaussian-level evaluation protocol.}
\label{sec:exp:protocol}
Standard 3DGS segmentation metrics render the labeled Gaussians into held-out views and score the resulting masks, so they measure visible-surface segmentation and cannot properly evaluate the labels of occluded or interior Gaussians, which are crucial for 3D interaction (see Fig.~\ref{fig:application} and Fig.~\ref{fig:limit2d}).
Tab.~\ref{tab:identity_completion} quantifies how little of the identity field this criterion constrains. Across the eight LERF-Mask and Mip-NeRF360 scenes, evidence-guided lifting leaves 31--66\% of all Gaussians unlabeled, yet assigning identities to every one of them changes the rendered mIoU by at most $0.02$ in either direction. More than half of a scene's primitives can thus carry arbitrary or missing identities without any rendered metric noticing, even though these are precisely the primitives that decide whether object removal and extraction leave artifacts behind.
We therefore evaluate 3D instance segmentation as \emph{per-Gaussian classification} rather than novel-view segmentation, scoring every individual Gaussian against the Replica mesh GT. We bring the trained Gaussians into the mesh frame with a rigid alignment estimated from matched camera centers, and assign each Gaussian a GT identity from its nearest mesh face. Since an object is a spatially coherent region bounded by its own surface, a Gaussian lying inside or behind that surface belongs to the same object as the surface enclosing it, so the nearest face provides the correct GT identity even for occluded and interior Gaussians.
We report four complementary measures: per-Gaussian accuracy (Acc), Hungarian-matched \emph{mIoU} and \emph{PQ}, and per-instance \emph{Chamfer} distance. Reporting Acc alongside mIoU/PQ is deliberate, as their gap exposes any residual over-merging.
\section{Experimental Result}
\label{sec:experimental_result}
\subsection{Quantitative Results}
\label{sec:quant_results}
\paragraph{Object-centric segmentation results.}
As shown in Tab.~\ref{table:lerf_quanti}, our method achieves the highest mIoU while maintaining comparable mAcc. Since mAcc measures coverage of the ground-truth region without penalizing predictions that leak outside it, an over-segmented method can score high mAcc by matching several IDs to one object, whereas mIoU penalizes such fragmentation. SAGA indeed matches 3.02 IDs per object on average, against 1.43 for ours.
\begin{table}[h!]
\centering
\small
\setlength{\tabcolsep}{3.5pt}
\begin{tabular}{@{}l|cc|cc@{}}
\toprule
\multirow{2}{*}{Model} &
\multicolumn{2}{c|}{MipNeRF360} &
\multicolumn{2}{c}{LERF-Masked} \\
\cmidrule(lr){2-3}
\cmidrule(l){4-5}
& mIoU$\uparrow$ & mAcc$\uparrow$
& mIoU$\uparrow$ & mAcc$\uparrow$ \\
\midrule
GS Grouping~\shortcite{ye2024gaussian}
& 0.75 & 0.87 & 0.77 & 0.86 \\
LabelGS~\shortcite{zhang2025labelgs}
& 0.70 & 0.94 & 0.55 & 0.95 \\
SAGA~\shortcite{cen2025segment}
& 0.81 & \textbf{0.97} & 0.71 & \textbf{0.96} \\
SemanticFoam~\shortcite{sharafeldin2026semantic}
& 0.82 & 0.94 & 0.78 & 0.88 \\
\textbf{GAIN-GS (Ours)}
& \textbf{0.85} & 0.93 & \textbf{0.81} & 0.90 \\
\bottomrule
\end{tabular}

\vspace{0.3em}

\setlength{\tabcolsep}{5pt}
\begin{tabular}{@{}lccc@{}}
\toprule
Model
& \textbf{Ours}
& SemanticFoam
& SAGA \\
\midrule
Avg. \# IDs per object
& \textbf{1.43}
& 1.50
& 3.02 \\
\bottomrule
\end{tabular}

\caption{
    \textbf{Object-centric segmentation results.} mIoU and mAcc on MipNeRF360 and LERF-Masked. The lower block reports the average number of IDs matched to each object, where a value near 1 indicates less over-segmentation.
}
\label{table:lerf_quanti}
\end{table}
\paragraph{Panoptic segmentation results.}
Our method achieves superior Mean \(\text{PQ}^{\text{scene}}\) on both \emph{large corridor} and \emph{old room} in Tab.~\ref{table:mos}. Unlike object-centric segmentation, which scores a selected set of objects, \(\text{PQ}^{\text{scene}}\) covers all instances in the scene, so the improvement indicates that our method remains effective under many objects and substantial occlusion.
\begin{table}[h]
\centering
\small
\setlength{\tabcolsep}{1.5pt}
\begin{tabular}{@{}l|cc|c@{}}
\toprule
\multirow{2}{*}{Model} &
\multicolumn{2}{c|}{Mean $\mathrm{PQ}^{\mathrm{scene}}\uparrow$} &
\multirow{2}{*}{Overall} \\
\cmidrule(lr){2-3}
& Large Corridor & Old Room & \\
\midrule
Panoptic-Lifting~\shortcite{siddiqui2023panoptic}
& 61.8 & 64.6 & 63.2 \\

Contrastive-Lift~\shortcite{bhalgat2023contrastive}
& 68.3 & 69.7 & 69.0 \\

OmniSeg3D-GS~\shortcite{ying2024omniseg3d}
& 66.7 & 65.2 & 66.0 \\

Unified-Lift~\shortcite{zhu2025rethinking}
& 70.2 & 67.8 & 69.0 \\

Unic-Lift~\shortcite{dhiman2026unic}
& 69.6 & 73.3 & 71.5 \\

\textbf{GAIN-GS (Ours)}
& \textbf{73.0} & \textbf{76.9} & \textbf{75.0} \\
\bottomrule
\end{tabular}
\caption{
    \textbf{Panoptic segmentation results.} Mean $\mathrm{PQ}^{\mathrm{scene}}$ on the MessyRooms dataset. Our method surpasses the strongest baseline by 3.5 points overall.
}
\label{table:mos}
\end{table}
\paragraph{3D Gaussian-level evaluation.}
In Tab.~\ref{table:eval3d_main}, evaluated directly against the Replica mesh, our method attains the best mean per-point accuracy and PQ among 3D instance-segmentation methods (see the supplement for additional baselines), and the gap widens over methods that are competitive under surface-only 2D metrics.
\begin{table}[h!]
\centering
\small
\setlength{\tabcolsep}{5.5pt}
\begin{tabular}{@{}ll|cc|c@{}}
\toprule
Metric & Method & Office & Room & \textbf{Mean} \\
\midrule
\multirow{4}{*}{Acc$\uparrow$}
 & GS Grouping~\shortcite{ye2024gaussian}   & 0.932 & 0.965 & 0.946 \\
 & SAGA~\shortcite{cen2025segment}                & 0.867 & 0.942 & 0.899 \\
 & Semantic Foam~\shortcite{sharafeldin2026semantic}       & 0.787 & 0.863 & 0.819 \\
 & \textbf{GAIN-GS (Ours)} & \textbf{0.958} & \textbf{0.965} & \textbf{0.961} \\
\midrule
\multirow{4}{*}{mIoU$\uparrow$}
 & GS Grouping ~\shortcite{ye2024gaussian}  & 0.815 & 0.813 & 0.814 \\
 & SAGA~\shortcite{cen2025segment}        & 0.622 & 0.659 & 0.638 \\
 & Semantic Foam~\shortcite{sharafeldin2026semantic}       & 0.304 & 0.383 & 0.338 \\
 & \textbf{GAIN-GS (Ours)} & \textbf{0.832} & \textbf{0.816} & \textbf{0.825} \\
\midrule
\multirow{4}{*}{PQ$\uparrow$}
 & GS Grouping~\shortcite{ye2024gaussian}   & 70.4 & 77.6 & 73.5 \\
 & SAGA~\shortcite{cen2025segment}        & 62.7 & 69.7 & 65.7 \\
 & Semantic Foam~\shortcite{sharafeldin2026semantic}       & 33.2 & 44.4 & 38.0 \\
 & \textbf{GAIN-GS (Ours)} & \textbf{74.6} & \textbf{80.2} & \textbf{77.0} \\
\midrule
\multirow{4}{*}{CD (m)$\downarrow$}
 & GS Grouping~\shortcite{ye2024gaussian}      & 0.319 & 0.207 & 0.271 \\
 & SAGA~\shortcite{cen2025segment}                 & 0.446 & 0.295 & 0.382 \\
 & Semantic Foam~\shortcite{sharafeldin2026semantic}       & 0.265 & 0.200 & 0.237 \\
 & \textbf{GAIN-GS (Ours)} & \textbf{0.236} & \textbf{0.169} & \textbf{0.207} \\
\bottomrule
\end{tabular}
\caption{
    \textbf{3D Gaussian-level results on Replica.}
    Per-point accuracy (Acc), Hungarian-matched mIoU and PQ ($\tau{=}0.5$), and per-instance Chamfer distance (CD).
}
\label{table:eval3d_main}
\end{table}
\begin{table}[h!]
\centering
\small
\setlength{\tabcolsep}{3pt}%
\begin{tabular}{@{}l|cc@{}}
\toprule
\multirow{2}{*}{Setting} & LERF/Mip360 & Messy Rooms \\
 & mIoU$\uparrow$ & PQ$^\text{scene}\uparrow$ \\
\midrule
\textbf{GAIN-GS (full)} & \textbf{0.841} & \textbf{75.0} \\
\midrule
w/o Geo.-guided 2D--3D Corr. & 0.784 {\footnotesize($-$0.057)} & 71.4 {\footnotesize($-$3.6)} \\
\makecell[l]{Gaussian-guided ID (sub.\ by\\video trackers~\shortcite{cheng2023tracking})} & 0.800 {\footnotesize($-$0.041)} & 56.3 {\footnotesize($-$18.7)} \\
w/o identity completion & 0.841 {\footnotesize($\pm$0.000)} & 74.9 {\footnotesize($-$0.1)} \\
\bottomrule
\end{tabular}%
\caption{\textbf{Component ablation under 2D metrics.} In-scene Gaussian identity completion is nearly invisible here and is instead evaluated in 3D (see Tab.~\ref{tab:replica_ablation}).}
\label{tab:ablation_component}
\end{table}
\subsection{Ablation Study}
We ablate each component on LERF/MipNeRF360 (mIoU) and Messy Rooms (\(\text{PQ}^{\text{scene}}\)), removing or degrading one at a time from the full model as shown in Tab.~\ref{tab:ablation_component}. Evidence-guided lifting cannot be removed under our scene representation, as integer identities cannot be optimized through rendered losses, so we ablate the three remaining design choices. 
\paragraph{Geometry-guided 2D to 3D correspondence.} Replacing the median-depth surface anchor with contribution-based (\(\alpha\)-weighted) matching has the largest effect on mIoU under 2D metrics, dropping it by 0.057, and lowers \(\text{PQ}^{\text{scene}}\) by 3.6. Anchoring to the observed surface, rather than to the primitives that contribute most to the rendered color, is what makes the 2D evidence land on the right Gaussians.
\paragraph{Gaussian-guided ID propagation.} Substituting an external video-propagation model (DEVA) for our 3D-side alignment costs 18.7 \(\text{PQ}^{\text{scene}}\), by far the most damaging change we tried, since a tracker's association errors are inherited wholesale.
\paragraph{In-scene identity completion.} Under the 2D evaluation, this step has a negligible effect on both metrics. Its effect appears only under the 3D protocol, where it raises per-Gaussian accuracy and mIoU by over \(0.23\) (see Tab.~\ref{tab:replica_ablation}) while leaving Chamfer distance  nearly unchanged. That contrast is itself evidence that metrics computed on rendered masks are blind to the regions this step recovers.
\begin{table}[h!]
\centering
\small
\setlength{\tabcolsep}{1pt}
\begin{tabular}{@{}l|cccc@{}}
\toprule
Method & Acc$\uparrow$ & mIoU$\uparrow$ & PQ$\uparrow$ & CD (m)$\downarrow$ \\
\midrule
\textbf{GAIN-GS (full)}     & \textbf{0.961} & \textbf{0.825} & \textbf{77.0} & \textbf{0.207} \\
\;\; w/o identity    completion & 0.724 & 0.584 & 54.4 & 0.209 \\
\midrule
$\Delta$ & $+$0.237 & $+$0.241 & $+$22.6 & $-$0.002 \\
\bottomrule
\end{tabular}
\caption{\textbf{3D Gaussian-level instance evaluation on Replica.} In-scene Gaussian identity completion greatly improves Acc, mIoU, and PQ while leaving Chamfer distance nearly unchanged.}
\label{tab:replica_ablation}
\end{table}
\subsection{Qualitative Results}
\label{sec:qual_results_fig}
In Fig.~\ref{fig:quali_seg}, we qualitatively compare our method with Gaussian Grouping~\citep{ye2024gaussian}, SAGA~\citep{cen2025segment}, and SemanticFoam~\citep{sharafeldin2026semantic} on object-centric segmentation. Our
method recovers accurate boundaries on challenging objects such as a small plastic container and a glass, whereas the baselines leave parts of the glass and the bottle in the top row unlabeled or fragment a single object into multiple identities, reflecting the missing supervision and clustering failures of blended continuous features.

\subsection{Applications}
\label{sec:applications}
Complete per-Gaussian labels, including for occluded and interior Gaussians, enable coherent object extraction from the scene.
Fig.~\ref{fig:quali_seg_app} shows the extraction of a tree and a water bottle, showing in each case the extracted object and the scene that remains. 
Our extractions are solid and free of stray primitives, and the scenes they leave behind show little residue where the objects stood. 
In contrast, Gaussian Grouping carries floaters along with the object, SAGA and Semantic Foam lose parts of the object.

\section{Conclusion}
\label{sec:conclusion}
We presented GAIN-GS, a geometry-anchored formulation that casts 3D instance segmentation as per-Gaussian classification rather than novel-view segmentation. Our pipeline anchors 2D mask evidence to the visible surface, resolves cross-view identity inconsistency through the Gaussians themselves, and completes occluded and interior regions with an in-scene classifier. Under both conventional rendered-view metrics and a direct 3D Gaussian-level protocol, our method achieves state-of-the-art per-Gaussian accuracy, mIoU, and PQ, and the completed labels enable clean object-level editing.
\section*{Acknowledgments}
This work was supported by the Basic Science Research Program through the National Research Foundation of Korea (NRF) funded by the MSIP (No. RS-2023-00240135).
We thank Junyong Kang for independently verifying the references and experimental results, reviewing the implementation, and assessing the reproducibility of our work.

\bibliographystyle{plainnat}
\bibliography{paper}

\clearpage
\appendix{\section*{Appendix}
\label{sec:appendix}

% Double-column float settings
\setcounter{dbltopnumber}{2}
\renewcommand{\dbltopfraction}{0.95}
\renewcommand{\textfraction}{0.05}
\renewcommand{\dblfloatpagefraction}{0.8}

\begin{strip}
\centering
\begin{minipage}{0.98\textwidth}

\hrule height 0.8pt

\captionsetup{
    type=algorithm,
    aboveskip=3pt,
    belowskip=3pt
}
\caption{Geometry-Anchored Per-Gaussian Instance Labeling}
\label{alg:ourpipeline}

\hrule height 0.4pt

\begin{algorithmic}[0]
\Require 3DGS scene $\{\mathcal{G}_i\}_{i=1}^{N}$; posed views $\mathcal{V}$ with raw 2D masks $\{M_v\}$; shell size $K$; epochs $T$; entropy threshold $\tau_H$
\Ensure per-Gaussian instance identities $Y^{\star}=(y_i^{\star})_{i=1}^{N}$

\Statex \textit{Stage 1: Geometry-guided correspondence (Sec.~\ref{method:mapping})}
\ForAll{$v\in\mathcal{V}$, pixels $p$}
    \State $i_v^{*}(p)\gets\arg\min_{i:\,\omega_v^{i}(p)>0}
    \bigl|d_v^{i}(p)-\bar{d}_v(p)\bigr|$
    \Comment{median-depth surface anchor}
    \State $\Omega_v(p)\gets i_v^{*}(p)$ and next $K{-}1$ Gaussians in ascending depth
    \Comment{thin surface shell}
\EndFor

\Statex \textit{Stage 2: Evidence-guided lifting (Sec.~\ref{method:lifting})}
\State t=1: local bootstrapping sweep over anchor neighborhoods (Sec.~\ref{sec:local_bootstrapping})

\For{$t=2,\dots,T$}
    \State $E_i(l)\gets 0$ \textbf{for all} $i,l$
    \ForAll{$v\in\mathcal{V}$}
        \State render identity map $\tilde{M}_v$ from current $\{y_i\}$
        \State $\phi_v(k)\gets\arg\max_{j\neq0}
        \operatorname{IoU}\bigl(R_v(k),\tilde{R}_v(j)\bigr)$;
        $M'_v\gets\phi_v(M_v)$
        \Comment{ID propagation}
        \State register raw regions with no rendered overlap as new identities
        \State $E_i\bigl(M'_v(p)\bigr)\mathrel{{+}{=}}\omega_v^{i}(p)$
        \textbf{for all} $p$, $i\in\Omega_v(p)$
        \Comment{evidence accumulation}
    \EndFor
    \State $y_i\gets\arg\max_l E_i(l)$
    \textbf{if} $\sum_l E_i(l)>0$,
    \textbf{else} $y_i\gets\varnothing$
    \Comment{commit identity}
\EndFor

\Statex \textit{Stage 3: In-scene identity completion (Sec.~\ref{method:completion})}
\State $y_i\gets\varnothing$ \textbf{for all} $i$ with normalized evidence entropy $H_i>\tau_H$
\Comment{keep decisive seeds}
\State $\mathcal{S}\gets\{i\mid y_i\neq\varnothing\}$;
$\mathcal{Q}\gets\{1,\dots,N\}\setminus\mathcal{S}$
\State fit $f_\theta$ on $\{(\mathbf{z}_i,y_i)\}_{i\in\mathcal{S}}$ with cross-entropy
\Comment{$\mathbf{z}_i$: encoded position $\oplus$ DC color}
\State $y_i^{\star}\gets y_i$ \textbf{for} $i\in\mathcal{S}$;
$y_i^{\star}\gets\arg\max_j f_{\theta^{\star}}(\mathbf{z}_i)_j$
\textbf{for} $i\in\mathcal{Q}$
\State \Return $Y^{\star}$
\end{algorithmic}

\hrule height 0.8pt

\end{minipage}
\end{strip}
In the supplementary material, we present additional technical details, experiments, and applications of our method:
\begin{itemize}
\item \textbf{Sec.~\ref{sec:supp_details}} – Additional method and implementation details, including pseudocode for our method.
\item \textbf{Sec.~\ref{sec:direct_3d_evaluation}} -- The direct 3D Gaussian-level evaluation
protocol:
coordinate alignment, ground-truth assignment, metric definitions,
and sensitivity analyses.
\item \textbf{Sec.~\ref{sec:supp_experiments}} -- Additional experimental results: baseline
selection and protocol compatibility; complete per-scene
quantitative results and sparse-view robustness; extended
ablations on the lifting epochs, entropy-based seed selection, and
the completion model; and additional application results on object
extraction and removal.
\item \textbf{Sec.~\ref{sec:supp_limitations}} – Limitations and future work.
\end{itemize}
\begin{table*}[!t]
\centering
\small
\setlength{\tabcolsep}{6pt}
\renewcommand{\arraystretch}{0.9}

\begin{tabular}{@{}l|cc|cc|cc@{}}
\toprule
&
\multicolumn{2}{c|}{\textit{figurines}}
&
\multicolumn{2}{c|}{\textit{ramen}}
&
\multicolumn{2}{c}{\textit{teatime}} \\
\cmidrule(lr){2-3}
\cmidrule(lr){4-5}
\cmidrule(lr){6-7}

Method
& Time & Storage
& Time & Storage
& Time & Storage \\
\midrule

Gaussian Grouping~\cite{ye2024gaussian}
& $\sim$86 min & 911 MB
& $\sim$62 min & 289 MB
& $\sim$93 min & 915 MB \\

SAGA~\cite{cen2025segment}
& \textbf{$\sim$46 min} & 812 MB
& $\sim$34 min & 289 MB
& $\sim$47 min & 885 MB \\

Semantic Foam~\cite{sharafeldin2026semantic}
& $\sim$364 min & 955 MB
& $\sim$305 min & 956 MB
& $\sim$377 min & 957 MB \\

\textbf{GAIN-GS (Ours)}
& \textbf{$\sim$46 min} & \textbf{710 MB}
& \textbf{$\sim$29 min} & \textbf{169 MB}
& \textbf{$\sim$39 min} & \textbf{648 MB} \\

\bottomrule
\end{tabular}

\caption{Training time and labeled-scene storage size comparison
across three scenes in the LERF-Mask dataset.}
\label{tab:overhead_lerfmask}
\end{table*}

\section{Additional Details}
\label{sec:supp_details}
\subsection{Local Evidence Bootstrapping}
\label{sec:local_bootstrapping}
At the beginning of instance lifting, all Gaussian identities are
unassigned, and the integer instance indices in the raw masks
$\{M_v\}_{v\in V}$ are independent across views. We first remap
every positive mask region to a globally unique placeholder
identity, so regions from different views share an identity only
after being associated through the common 3D Gaussians. We then
bootstrap a shared scene-level identity space through overlapping
local view groups: in one local sweep, every view $v_a\in V$ is
processed once as an anchor together with its nearest views
$\mathcal{N}(v_a)$.

For each anchor $v_a$, we first store the current persistent
Gaussian labeling $Y$, then lift the anchor mask $M_{v_a}$ onto its
visible surface Gaussians using the geometry-guided correspondence
of Sec.~\ref{method:mapping} of the main paper. This anchor lift assigns identities
only to Gaussians that are still unassigned, preserving all
previously assigned ones, and produces a temporary labeling
$\widehat{Y}_a$ whose sole purpose is to transfer the anchor
identity space to the neighboring views rather than to update the
persistent labeling.

For every neighboring view $u\in\mathcal{N}(v_a)$, we render
$\widehat{Y}_a$ through Eq.~(\ref{eq:render_map}) of the main paper, obtaining the
rendered instance map $\widetilde{M}_{u\mid a}$, and compare each
region of the current mask $M_u$ with the rendered regions by
pairwise IoU. During this local stage we use a greedy one-to-one
variant of Eq.~(\ref{eq:realloc}): candidate matches are processed in descending
IoU order, and each rendered identity can be assigned to at most
one mask region. The resulting aligned mask $M'_{u\mid a}$ is thus
expressed in the identity space induced by the current Gaussian
labeling.

After aligning all neighboring masks, we discard the temporary
anchor lift and compute local evidence from the aligned masks
alone:
\begin{equation}
\begin{aligned}
E_{i,a}^{\mathrm{local}}(\ell)
&=\sum_{u\in\mathcal{N}(v_a)}\sum_{p:\,i\in\Omega_u(p)}
\omega_u^i(p)\,\mathbf{1}\!\left[M'_{u\mid a}(p)=\ell\right],\\
\ell_{i,a}^{\star}
&=
\begin{cases}
\displaystyle
\arg\max_{\ell}E_{i,a}^{\mathrm{local}}(\ell),
& \textstyle\sum_{\ell}E_{i,a}^{\mathrm{local}}(\ell)>0,\\[4pt]
\emptyset, & \text{otherwise},
\end{cases}
\end{aligned}
\label{eq:local}
\end{equation}
where $\Omega_u(p)$ and $\omega_u^i(p)$ are the surface shell and
blending weight of Secs.~\ref{method:mapping} and~\ref{method:lifting} of the main paper. The
persistent labeling $Y$ is then updated only where it is still
empty:
\begin{equation}
y_i=
\begin{cases}
\ell_{i,a}^{\star}, & y_i=\emptyset,\\[4pt]
y_i, & \text{otherwise}.
\end{cases}
\label{eq:local_final_label}
\end{equation}
Finally, we render the updated persistent labels into every view in
$\{v_a\}\cup\mathcal{N}(v_a)$ and realign its stored mask with the
same greedy one-to-one matching. Because a view can belong to
multiple overlapping anchor neighborhoods, a mask refined by one
anchor is reused when processing subsequent anchors, and the shared
identity space propagates across the view set through the repeated
cycle
\[
M_{v_a}\rightarrow\widehat{Y}_a
\rightarrow\{M'_{u\mid a}\}_{u\in\mathcal{N}(v_a)}
\rightarrow Y
\rightarrow\{M_v\}_{v\in\{v_a\}\cup\mathcal{N}(v_a)}.
\]
After all anchors have been processed, the persistent Gaussian
labels and the refined masks initialize the global
propagation--accumulation epochs of Sec.~\ref{method:lifting} of the main paper.

\subsection{Implementational Details}
\paragraph{Scene reconstruction and lifting.}
Following the reconstruction settings of the other baselines~\cite{zhu2025rethinking,cen2025segment,ye2024gaussian} and RaDe-GS~\cite{zhang2026rade}, we reconstruct each scene for 30k iterations using a RaDe-GS-style geometry-aware training setup, with densification performed until 10k iterations. We optimize an L1 + D-SSIM photometric loss together with a depth--normal consistency loss, which is activated after 7k iterations with a weight of $\lambda{=}0.05$. Our method is then applied to the frozen reconstructed scene. We use a surface shell of $K{=}7$ Gaussians per pixel and run $T{=}7$ propagation--accumulation epochs. The first epoch performs the local bootstrapping sweep described in \cref{sec:local_bootstrapping}, using the $|\mathcal{N}(v_a)|{=}5$ nearest views following the neighborhood construction of \citet{zhang2026rade}. The complete lifting procedure is summarized in \cref{alg:ourpipeline}.

\paragraph{Label and evidence representation.}
At the implementation level, the unassigned state $\emptyset$ is
represented by integer index $0$, while positive indices
$\{1,\ldots,J\}$ denote discovered object identities. Raw positive
mask indices are treated as view-local and remapped to globally
unique placeholder indices before local bootstrapping. At the
beginning of each global epoch, the evidence accumulator is reset
over the currently active identities, and positive identity indices
are compacted into a contiguous range between epochs; this
remapping does not alter the induced instance partition. Every
valid pixel--Gaussian association adds its alpha-compositing weight
to the corresponding evidence entry, and if the largest accumulated
evidence is shared by multiple identities, the Gaussian is left
unassigned rather than resolved by an arbitrary index order. The
final seed--query partition follows Eqs.~(\ref{eq:entropy_gate}) and~(\ref{eq:seed_query}) of the main
paper: positive Gaussians that pass the entropy gate form the seed
set $\mathcal{S}$, and all remaining Gaussians form the query set
$\mathcal{Q}$.
\begin{table*}[t!]
\centering
\small
\setlength{\tabcolsep}{5pt}
\begin{tabular}{@{}ll|ccccccc|c@{}}
\toprule
Metric & Method & office\_0 & office\_2 & office\_3 & office\_4 & room\_0 & room\_1 & room\_2 & \textbf{Mean} \\
\midrule
\multirow{4}{*}{Acc$\uparrow$}
 & \textbf{GAIN-GS (Ours)} & \textbf{0.974} & \textbf{0.947} & \textbf{0.954} & \textbf{0.958} & \underline{0.961} & \textbf{0.982} & \underline{0.953} & \textbf{0.961} \\
 & Gaussian Grouping   & \underline{0.960} & \underline{0.933} & \underline{0.905} & \underline{0.931} & 0.959 & 0.971 & \textbf{0.964} & \underline{0.946} \\
 & Unified-Lift        & 0.956 & 0.908 & 0.870 & 0.911 & \textbf{0.964} & \underline{0.973} & 0.946 & 0.933 \\
  & SAGA        & 0.922 & 0.808 & 0.843 & 0.893 & 0.933 & 0.957  & 0.937 & 0.899 \\
 & Semantic Foam       & 0.875 & 0.665 & 0.744 & 0.862 & 0.862 & 0.917 & 0.810 & 0.819 \\
\midrule
\multirow{4}{*}{mIoU$\uparrow$}
 & \textbf{GAIN-GS (Ours)} & \underline{0.742} & \textbf{0.851} & \textbf{0.871} & \textbf{0.865} & \textbf{0.777} & \underline{0.800} & \textbf{0.871} & \textbf{0.825} \\
 & Gaussian Grouping   & \textbf{0.835} & \underline{0.835} & \underline{0.747} & \underline{0.843} & \underline{0.757} & \textbf{0.813} & \underline{0.870} &\underline{0.814} \\
 & Unified-Lift        & 0.582 & 0.597 & 0.445 & 0.663 & 0.639 & 0.682 & 0.564 & 0.596 \\
  & SAGA        & 0.599 & 0.615 & 0.605 & 0.667 & 0.585 & 0.684 & 0.708 & 0.638 \\
 & Semantic Foam       & 0.422 & 0.159 & 0.203 & 0.431 & 0.367 & 0.459 & 0.322 & 0.338 \\
\midrule
\multirow{4}{*}{PQ$\uparrow$}
 & \textbf{GAIN-GS (Ours)} & \textbf{70.1} & \textbf{71.9} & \textbf{79.6} & \textbf{76.9} & \textbf{75.8} & \textbf{80.0} & \textbf{84.8} & \textbf{77.0} \\
 & Gaussian Grouping   & \underline{69.8} & \underline{70.6} & \underline{67.1} & \underline{74.1} & \underline{70.0} & \underline{79.7} & \underline{83.2} & \underline{73.5} \\
 & Unified-Lift        & 49.3 & 50.4 & 41.3 & 45.4 & 57.7 & 62.1 & 54.4 & 51.5 \\
  & SAGA        & 63.0 & 58.9 & 63.8 & 65.0 & 64.2 & 71.3 & 73.6 & 65.7 \\
 & Semantic Foam       & 46.6 & 18.3 & 24.9 & 43.1 & 43.1 & 50.4 & 39.7 & 38.0 \\
\midrule
\multirow{4}{*}{Chamfer (m)$\downarrow$}
 & \textbf{GAIN-GS (Ours)} & \underline{0.313} & \textbf{0.202} & \textbf{0.213} & \textbf{0.214} & \underline{0.218} & \underline{0.133} & \textbf{0.157} & \textbf{0.207} \\
 & Gaussian Grouping   & 0.358 & \underline{0.256} & 0.388 & 0.273 & 0.345 & \textbf{0.111} & ~\underline{0.165} & 0.271 \\
 & Unified-Lift        & 0.446 & 0.485 & 0.564 & 0.611 & 0.452 & 0.401 & 0.413 & 0.482 \\
  & SAGA        & 0.378 & 0.452 & 0.400 & 0.556 & 0.344 & 0.327 & 0.216 & 0.382 \\
 & Semantic Foam       & \textbf{0.219} & 0.297 & \underline{0.315} & \underline{0.227} & \textbf{0.110} & 0.186 & 0.305 & ~\underline{0.237} \\
\bottomrule
\end{tabular}
\caption{
    \textbf{Per-scene 3D Gaussian-level results on Replica (full GT).}
    Per-point accuracy (Acc), Hungarian-matched mIoU and PQ ($\tau{=}0.5$ by default), and
    per-instance Chamfer distance, for every Replica scene. We compare our method against prior lifting baselines. The best and second-best results in each column are shown in \textbf{bold} and \underline{underlined}, respectively.
}
\label{tab:replica_3d_per_scene}
\end{table*}

\paragraph{Identity completion classifier.}
We center each Gaussian position at the center of the scene
bounding box and divide it by half of the longest bounding-box
dimension, preserving the relative aspect ratio of the scene. The
normalized coordinate $\bar{\mathbf{x}}_i$ is expanded with an
8-frequency Fourier positional encoding,
\[
\gamma(\bar{\mathbf{x}}_i)
=
\bigl[
\bar{\mathbf{x}}_i,\,
\bigl\{\sin(2^k\pi\bar{\mathbf{x}}_i),\,
\cos(2^k\pi\bar{\mathbf{x}}_i)\bigr\}_{k=0}^{7}
\bigr],
\]
yielding $3+2(8)(3)=51$ positional dimensions, and concatenated
with the three degree-zero spherical-harmonic coefficients for a
54-dimensional input. Higher-order spherical-harmonic coefficients
are excluded because their effective color varies with viewing
direction, whereas identity completion requires a view-independent
per-Gaussian representation. All 54 dimensions are standardized
using per-scene statistics computed over the complete frozen
Gaussian cloud. The classifier $f_\theta$ consists of eight hidden
blocks of width 256, each a linear layer followed by LayerNorm,
GELU, and dropout with probability $0.1$, and a separate $J$-way
linear classification head, totaling $478{,}720+257J$ parameters
($\approx$0.5M), where $J$ is the number of positive identities
discovered in the scene.
\paragraph{Classifier optimization and inference.} We train the scene-specific classifier for 3{,}000 optimization steps using AdamW with learning rate $10^{-3}$, weight decay $10^{-4}$, and batch size 8{,}192. We minimize a class-weighted cross-entropy loss. For an identity containing $n_j$ accepted seeds, its weight is proportional to $\sqrt{\bar{n}/n_j}$, where $\bar{n}$ is the mean seed count over the identities present in the scene; weights are clipped to a maximum of $10$. We clip the gradient norm to $5$ and use neither a learning rate schedule nor validation-based early stopping. The production classifier is fitted using all accepted seeds. If the seed set exceeds $1.3$ million Gaussians, we apply class-balanced subsampling while retaining at least one seed from every discovered identity. At inference, we evaluate the classifier without gradients in chunks of 32{,}768 Gaussians. Each query is assigned the positive identity with maximum softmax probability, while all original seed identities are copied unchanged to the completed labeling. The predicted integer identities are then written directly to the Gaussian cloud, and the classifier can be discarded. 

\paragraph{Hardware and storage.}
All experiments are conducted on a single NVIDIA A6000 GPU
(48\,GB).
Table~\ref{tab:overhead_lerfmask} compares the total processing time
of the segmentation stage and the storage size of the resulting
labeled scene on three LERF-Mask scenes; for the baselines, time
covers their feature optimization, and for ours, the full lifting
and completion pipeline on the frozen reconstruction. Our method is
the fastest on all three scenes, requiring $\sim$29--46 minutes per
scene, comparable to SAGA and up to $8\times$ faster than Semantic
Foam ($\sim$305--377 minutes), whose rendered-feature optimization
dominates its cost. Our labeled scenes are also the smallest
throughout ($169$--$710$\,MB), since our method stores a single
integer identity per Gaussian, whereas the baselines attach
high-dimensional feature vectors to every primitive.

\section{\texorpdfstring{Direct 3D Gaussian-Level \\ Evaluation Protocol}{Direct 3D Gaussian-Level Evaluation Protocol}}
\label{sec:direct_3d_evaluation}

\paragraph{Overview.}
This protocol produces the 3D Gaussian-level results reported in
Tab.~\ref{table:eval3d_main} of the main paper and
Tab.~\ref{tab:replica_3d_per_scene}. As Tab.~\ref{tab:identity_completion}
of the main paper shows, rendered-mask evaluation leaves the identities
of 31--66\% of a scene's Gaussians unconstrained, so we score every
Gaussian's identity directly against the annotated mesh. The protocol
operates on the reconstructed Gaussian cloud itself, without rendering
it into evaluation views, voxelizing it, or resampling it into a
separate point cloud.

\subsection{Evaluation Inputs and Coordinate Alignment}
\label{sec:eval3d_alignment}

\paragraph{Evaluation inputs.}
For each scene, we evaluate the final reconstructed Gaussian cloud,
i.e., the checkpoint with the largest iteration index. From each
Gaussian $\mathcal{G}_i$, the evaluator reads its center
$\mathbf{x}_i\in\mathbb{R}^{3}$, predicted instance index
$\hat{y}_i$. The instance field, stored
as floating point, is rounded back to integer indices. Positive indices $\hat{y}_i>0$ denote predicted
object instances, whereas non-positive indices correspond to
unassigned Gaussians; the latter form no predicted
instance but remain in the valid set for Accuracy.

Note that the protocol requires only per-point positions and
integer instance labels; Gaussian-specific attributes such as
scale, rotation, or opacity never enter any metric. It therefore
applies unchanged to representations that are not Gaussian
splats: for SemanticFoam~\cite{sharafeldin2026semantic}, whose
underlying representation is not a set of 3D Gaussians, we
evaluate its labeled point cloud under the identical alignment,
GT assignment, and metrics.

\paragraph{Camera correspondences.}
The reconstructed Gaussians live in the COLMAP coordinate frame,
whereas the annotated Replica mesh is defined in the Habitat
coordinate frame. Since the training views are registered in both
frames, we use their camera centers as correspondences for
alignment. For the $k$-th COLMAP world-to-camera extrinsic
$(\mathbf{R}^{c}_k,\mathbf{t}^{c}_k)$, the camera center in the
COLMAP frame is
\begin{equation}
    \mathbf{c}^{\mathrm{col}}_k
    =
    -(\mathbf{R}^{c}_k)^{\!\top}\mathbf{t}^{c}_k,
    \label{eq:eval3d_colmap_center}
\end{equation}
and the corresponding mesh-frame center
$\mathbf{c}^{\mathrm{mesh}}_k$ is the translation component of the
$k$-th camera-to-world pose in the Replica trajectory. The two
trajectories are paired by frame index, recovered from each COLMAP
image filename, and only indices with a valid entry in both
trajectories are retained.

\paragraph{Similarity alignment.}
Given the $M$ paired camera centers, we estimate the
seven-degree-of-freedom similarity transform
\begin{equation}
    \mathcal{T}(\mathbf{x})
    =
    s\mathbf{R}\mathbf{x}+\mathbf{t},
    \qquad
    s>0,\quad \mathbf{R}\in\mathrm{SO}(3),
    \label{eq:eval3d_similarity}
\end{equation}
by minimizing the camera-center registration error
\begin{equation}
    (s^\star,\mathbf{R}^\star,\mathbf{t}^\star)
    =
    \arg\min_{s,\mathbf{R},\mathbf{t}}
    \sum_{k=1}^{M}
    \left\|
        \mathbf{c}^{\mathrm{mesh}}_k
        -
        \left(
            s\mathbf{R}\mathbf{c}^{\mathrm{col}}_k+\mathbf{t}
        \right)
    \right\|_2^2,
    \label{eq:eval3d_alignment_objective}
\end{equation}
using the closed-form solution of
Umeyama~\cite{umeyama1991least}, including its reflection guard so
that $\det(\mathbf{R}^\star)=+1$. All correspondences receive equal
weight, and no RANSAC, ICP, or subsequent mesh-based refinement is
applied on top of this closed-form estimate. Every Gaussian center
is then brought into the mesh frame as
\begin{equation}
    \widetilde{\mathbf{x}}_i
    =
    s^\star\mathbf{R}^\star\mathbf{x}_i+\mathbf{t}^\star.
    \label{eq:eval3d_aligned_gaussian}
\end{equation}
The estimated transform is computed once per scene and reused
across all metric variants; its quality is verified in
Sec.~\ref{sec:eval3d_gt} after the Gaussian-to-mesh distances are defined.

\begin{table}[t]
\centering
\small
\setlength{\tabcolsep}{3pt}
\begin{tabular}{l|cc|c}
\toprule
\multirow{2}{*}{Method} & \multicolumn{2}{c|}{Scene mean} & Worst scene \\
 & Median & 90th-pct. & Median \\
\midrule
Gaussian Grouping & 0.92 & 3.40 & 1.09 \\
Unified-Lift      & 0.92 & 3.41 & 1.09 \\
Semantic Foam     & 1.73 & 9.89 & 2.31 \\
GAIN-GS (Ours)    & 1.40 & 6.61 & 4.25 \\
\bottomrule
\end{tabular}
\caption{\textbf{Alignment quality diagnostics.} Distances (cm,
lower is better) from aligned representation centers to their nearest
mesh-face centroids: per-scene median and 90th percentile averaged
over the seven Replica scenes, and the worst per-scene median. All
scenes of all methods fall below the 5\,cm inspection threshold.}
\label{tab:align_diagnostics}
\end{table}

\subsection{Ground-Truth Assignment and Alignment Verification}
\label{sec:eval3d_gt}

\paragraph{Nearest-face-centroid assignment.}
Let $\mathcal{F}$ denote the triangular faces of the annotated
Replica mesh, and let $\mathbf{q}_f$ be the centroid (vertex mean)
of face $f$. We assign every aligned Gaussian to its nearest face
centroid:
\begin{align}
    f_i^\star
    &=
    \arg\min_{f\in\mathcal{F}}
    \left\|
        \widetilde{\mathbf{x}}_i-\mathbf{q}_f
    \right\|_2,\\
    d_i
    &=
    \left\|
        \widetilde{\mathbf{x}}_i
        -
        \mathbf{q}_{f_i^\star}
    \right\|_2.
    \label{eq:eval3d_nn_dist}
\end{align}
The provisional ground-truth identity $y_i$ of Gaussian
$\mathcal{G}_i$ is the object ID of $f_i^\star$ in the Replica
annotation. Two simplifications apply. First, we use the
centroid-to-point distance rather than the exact point-to-triangle
distance; since Replica meshes are densely and near-uniformly
triangulated, the two differ by at most the face radius, which is
negligible relative to the centimetre-scale distances relevant to the alignment diagnostics below. Second, each Gaussian is represented by its
center only: scale, rotation, and anisotropic spatial support do
not enter the assignment, so a Gaussian is attributed to the single
object nearest to its mean.

\paragraph{Void filtering.}
The Replica metadata map each mesh object ID to a semantic label. A
Gaussian is ignored when its nearest face is associated with a
non-positive object or semantic label. All remaining positive object
IDs are treated as candidate ground-truth instances. Ignored Gaussians
are assigned the evaluation ignore index $-1$ and do not participate
in matching or metric computation.

\paragraph{Alignment diagnostics.}
To verify each estimated transform, we record two diagnostics: the
camera-center residual
\begin{equation}
    r_k
    =
    \left\|
        s^\star\mathbf{R}^\star
        \mathbf{c}^{\mathrm{col}}_k
        +
        \mathbf{t}^\star
        -
        \mathbf{c}^{\mathrm{mesh}}_k
    \right\|_2
    \label{eq:eval3d_cam_residual}
\end{equation}
of every matched camera, and the median and 90th percentile of the
Gaussian-to-centroid distances $d_i$ defined above.
Table~\ref{tab:align_diagnostics} summarizes these diagnostics for
all evaluated methods: the mean median distance ranges from
0.9 to 1.7\,cm per method, and no scene exceeds $5$\,cm. Alignment
quality is therefore not a differentiating factor between methods,
and the metric differences in Table~\ref{tab:replica_3d_per_scene}
reflect the primitive identity fields rather than registration
error. These diagnostics only assess alignment quality and never
alter or re-optimize the estimated transform.

\subsection{Evaluation Metrics}
\label{sec:eval3d_metrics}
We report four metrics on the valid set $\mathcal{V}$, i.e., all
Gaussians whose assigned ground-truth identity is non-void:
Hungarian-matched mIoU and PQ, dominant-label Accuracy, and
per-instance Chamfer distance. The four metrics share the aligned
Gaussian centers and GT assignments of \cref{sec:eval3d_gt}, but
differ in how predicted identities are associated with GT objects:
mIoU and PQ use a one-to-one Hungarian matching, so they penalize
fragmented or duplicated instances, whereas Accuracy and Chamfer
distance use a many-to-one dominant-GT association, so they measure
within-cluster consistency and geometric fidelity irrespective of
instance bijection. Reporting both families is deliberate: a gap
between Accuracy and mIoU exposes residual over-segmentation or
over-merging that either metric alone would conceal. Throughout,
$\mathcal{P}=\{p>0 \mid \exists i\in\mathcal{V}:\hat{y}_i=p\}$
and $\mathcal{Y}=\{g>0 \mid \exists i\in\mathcal{V}:y_i=g\}$ denote
the positive predicted and GT identity sets.

\paragraph{mIoU.}
Since predicted identities and Replica object IDs use unrelated
index spaces, we first match them one-to-one. For each pair
$(p,g)\in\mathcal{P}\times\mathcal{Y}$, the Gaussian-membership IoU
is
\begin{equation}
    \operatorname{IoU}_{pg}
    =
    \frac{I_{pg}}{P_p+G_g-I_{pg}},
    \label{eq:eval3d_membership_iou}
\end{equation}
where
$P_p=|\{i\in\mathcal{V}\mid\hat{y}_i=p\}|$,
$G_g=|\{i\in\mathcal{V}\mid y_i=g\}|$, and
$I_{pg}=|\{i\in\mathcal{V}\mid\hat{y}_i=p\land y_i=g\}|$
count Gaussian memberships; the IoU thus measures overlap in
Gaussian membership, not a voxelized or continuous-volume overlap.
The Hungarian algorithm yields the permutation-invariant assignment
$\mathcal{A}^{\star}=\arg\max_{\mathcal{A}}
\sum_{(p,g)\in\mathcal{A}}\operatorname{IoU}_{pg}$ over one-to-one
prediction--GT assignments $\mathcal{A}$, and matches below the
acceptance threshold are discarded afterwards:
$\mathcal{M}_{\tau}=\{(p,g)\in\mathcal{A}^{\star}\mid
\operatorname{IoU}_{pg}\geq\tau\}$ with $\tau=0.5$. The direct 3D
mIoU is then a macro-average over GT instances, where an unmatched
GT instance contributes zero:
\begin{equation}
    \operatorname{mIoU}_{3D}
    =
    \frac{1}{|\mathcal{Y}|}
    \sum_{g\in\mathcal{Y}}
    \begin{cases}
        \operatorname{IoU}_{pg},
        & (p,g)\in\mathcal{M}_{\tau},\\
        0,
        & \text{otherwise},
    \end{cases}
    \label{eq:eval3d_miou}
\end{equation}
so the metric penalizes both inaccurate matched partitions and
completely missed GT objects.

\paragraph{PQ.}
From the same accepted matches, we count
$TP=|\mathcal{M}_{\tau}|$ true positives,
$FP=|\mathcal{P}|-TP$ unmatched predictions, and
$FN=|\mathcal{Y}|-TP$ missed GT objects, and follow the standard
decomposition into segmentation and recognition
quality~\cite{kirillov2019panoptic}:
\begin{equation}
    \operatorname{PQ}_{3D}
    =
    \underbrace{
        \frac{1}{TP}
        \sum_{(p,g)\in\mathcal{M}_{\tau}}
        \operatorname{IoU}_{pg}
    }_{\operatorname{SQ}_{3D}}
    \cdot
    \underbrace{
        \frac{TP}{TP+\tfrac{1}{2}FP+\tfrac{1}{2}FN}
    }_{\operatorname{RQ}_{3D}},
    \label{eq:eval3d_pq}
\end{equation}
with $\operatorname{SQ}_{3D}=0$ when $TP=0$. All three quantities
lie in $[0,1]$; for consistency with prior work, we report
$\operatorname{PQ}_{3D}$ on a percentage scale in the result
tables.

\paragraph{Accuracy.}
Accuracy scores every Gaussian individually: a Gaussian is correct
if its own GT identity matches the GT object that its predicted
cluster corresponds to. Since predicted and GT indices live in
unrelated spaces, this requires translating each predicted cluster
$p$ into the GT index space first, for which we use a many-to-one
dominant-GT association rather than the one-to-one matching above:
\begin{equation}
    D(p) = \arg\max_{g\in\mathcal{Y}} \left|\left\{ i\in\mathcal{V}
    \,\middle|\, \hat{y}_i=p \land y_i=g \right\}\right|,
    \label{eq:eval3d_dominant_gt}
\end{equation}
with exact ties resolved toward the smallest GT ID. The mapping is
constructed for every stored prediction index, including
non-positive ones, so unassigned Gaussians remain in the valid set
and are scored like any other cluster. Accuracy is the fraction of
Gaussians whose own GT identity agrees with the dominant identity
of their cluster:
\begin{equation}
    \operatorname{Acc}_{3D}
    =
    \frac{1}{|\mathcal{V}|}
    \sum_{i\in\mathcal{V}}
    \mathbf{1}
    \left[
        D(\hat{y}_i)=y_i
    \right],
    \label{eq:eval3d_point_acc}
\end{equation}
i.e., the point-level purity of the predicted partition. The
many-to-one association makes the two metric families complementary:
merging several GT objects into one cluster lowers Accuracy itself,
since the minority Gaussians disagree with their cluster's dominant
identity, whereas splitting one object into several clusters leaves
Accuracy intact but is penalized by the Hungarian-matched mIoU.
A high Accuracy paired with a low mIoU is therefore the signature
of residual fragmentation.

\paragraph{Chamfer distance.}
Chamfer distance evaluates the geometric fidelity of each predicted
instance. For a positive predicted identity $p>0$, we compute the
standard symmetric Chamfer distance~\cite{fan2017point}
$\operatorname{CD}(p)$ between its aligned Gaussian centers
$\mathcal{A}_p=\{\widetilde{\mathbf{x}}_i \mid i\in\mathcal{V},\,
\hat{y}_i=p\}$ and the face centroids of its dominant GT object
$D(p)$, using unsquared Euclidean distances and summing the two
directional means without a factor of $1/2$; distances are in
metres in the mesh frame. A low $\operatorname{CD}(p)$ certifies an
extraction that is both clean (no stray Gaussians far from the
object) and complete (no missing parts). The scene-level score is
the mean over all positive predicted instances; a GT object never
selected as dominant does not contribute.

\begin{table}[t]
\centering
\small
\setlength{\tabcolsep}{2.5pt}
% --- (a) tau sweep ---
\begin{tabular}{l|cc|cc|cc}
\multicolumn{7}{@{}l}{\textit{(a) IoU acceptance threshold $\tau$}} \\
\toprule
\multirow{2}{*}{Method} & \multicolumn{2}{c|}{$\tau{=}0.25$}
 & \multicolumn{2}{c|}{$\tau{=}0.50$} & \multicolumn{2}{c}{$\tau{=}0.75$} \\
 & mIoU & PQ & mIoU & PQ & mIoU & PQ \\
\midrule
GAIN-GS (Ours)    & \textbf{0.837} & \textbf{78.1} & \textbf{0.825} & \textbf{77.0} & \textbf{0.754} & \textbf{70.3} \\
Gaussian Grouping & 0.827 & 74.0 & 0.814 & 73.5 & 0.688 & 61.4 \\
Unified-Lift      & 0.635 & 55.0 & 0.596 & 51.5 & 0.468 & 40.4 \\
Semantic Foam     & 0.375 & 42.2 & 0.338 & 38.0 & 0.232 & 26.2 \\
\bottomrule
\end{tabular}

\vspace{4pt}

% --- (b) GT assignment rule ---
\begin{tabular}{l|cccc}
\multicolumn{5}{@{}l}{\textit{(b) GT assignment: max $|\Delta|$, $k{=}1$ vs.\ $k{=}5$ majority}} \\
\toprule
Method & mIoU & PQ & Acc & CD (m) \\
\midrule
GAIN-GS (Ours)    & 0.003 & 0.1 & 0.000 & 0.004 \\
Gaussian Grouping & 0.003 & 0.3 & 0.000 & 0.000 \\
Unified-Lift      & 0.004 & 0.3 & 0.000 & 0.003 \\
Semantic Foam     & 0.001 & 0.1 & 0.000 & 0.000 \\
\bottomrule
\end{tabular}
\caption{\textbf{Protocol sensitivity (7-scene mean, Replica).}
\textit{(a)} Sweeping the Hungarian acceptance threshold $\tau$
preserves the method ranking under both mIoU and PQ at every
threshold. \textit{(b)} Replacing the nearest-face GT assignment
with a $k{=}5$ majority vote over the nearest face centroids
changes every mean score by at most $0.004$.}
\label{tab:eval3d_sensitivity}
\end{table}

\subsection{Evaluation Configurations and Aggregation}
\label{sec:eval3d_variants}

\paragraph{Configuration and sensitivity.}
The primary evaluation uses the post-matching IoU threshold
$\tau=0.5$. Neither of the protocol's two discretionary choices
affects the conclusions (Tab.~\ref{tab:eval3d_sensitivity}):
sweeping $\tau\in\{0.25,0.5,0.75\}$ preserves the method ranking
under both mIoU and PQ at every threshold, and replacing the
nearest-face GT assignment with a $k{=}5$ majority vote changes
the mean scores by at most $0.004$. The nearest-face-centroid
assignment is computed once per scene and shared by all metrics.

\paragraph{Cross-scene aggregation.}
We evaluate the seven Replica scenes
\texttt{office\_0}, \texttt{office\_2}, \texttt{office\_3},
\texttt{office\_4}, \texttt{room\_0}, \texttt{room\_1}, and
\texttt{room\_2}. For mIoU, PQ, and Accuracy, we compute one score
independently per scene and report the unweighted arithmetic mean
of the seven scene-level scores; Gaussians are never pooled across
scenes, so a scene with more Gaussians or more object instances
does not receive greater weight.

\begin{table*}[t!]
\centering
\small
\renewcommand{\arraystretch}{0.9}
% \resizebox{0.8\linewidth}{!}{
\begin{tabular}{@{}l|c|cc|cc|cc@{}}
\toprule
\multirow{2}{*}{Model} & 
\multirow{2}{*}{mIoU$\uparrow$ / mAcc$\uparrow$} &
\multicolumn{2}{c|}{\textbf{Figurines}} &
\multicolumn{2}{c|}{\textbf{Ramen}} &
\multicolumn{2}{c}{\textbf{Teatime}} \\
\cmidrule(l){3-8}
& & mIoU$\uparrow$ & mAcc$\uparrow$ 
  & mIoU$\uparrow$ & mAcc$\uparrow$ 
  & mIoU$\uparrow$ & mAcc$\uparrow$ \\ 
\midrule
GS-Grouping~\cite{ye2024gaussian} ($1/2$) & 0.68 / \underline{0.88}
& \underline{0.81} &  0.89
& 0.54 & \textbf{0.95} 
& 0.70  & 0.80
\\
SAGA~\cite{cen2025segment} ($1/2$) & \underline{0.77} / 0.86
& \underline{0.81}  & \underline{0.91}
& \underline{0.71} & 0.78 
& \underline{0.78} & \underline{0.87} 
\\
SemanticFoam~\cite{sharafeldin2026semantic} ($1/2$) & 0.61 / 0.83
& 0.75 & 0.85
& 0.48 & \underline{0.90}
& 0.59 & 0.73 
\\
\textbf{GAIN-GS (Ours)} ($1/2$) & \textbf{0.80} / \textbf{0.91}
& \textbf{0.84} & \textbf{0.93}
& \textbf{0.77} & 0.89
& \textbf{0.79} & \textbf{0.89} 
\\
\bottomrule
\end{tabular}
\caption{
\textbf{Sparse-view object-centric segmentation on LERF-Masked.}
We use an interleaved \texttt{llffhold}=2 split, holding out one
of every two views for evaluation and using only the remaining
views for instance lifting.
We report mIoU and mAcc for each scene, together with their mean
over \emph{Figurines}, \emph{Ramen}, and \emph{Teatime}.
All methods are evaluated under the same sparse-view split.
The best and second-best results in each column are shown in
\textbf{bold} and \underline{underlined}, respectively.
}
\label{tab:lerf_sparse}
\end{table*}

\begin{table*}[h]
\centering
\small
\setlength{\tabcolsep}{3.5pt}
\begin{tabular}{@{}l c cccc cccc@{}}
\toprule
\multirow{2}{*}{Model} &
\multicolumn{4}{c}{Old Room Environment} &
\multicolumn{4}{c}{Large Corridor Environment} &
\multirow{2}{*}{Mean} \\
\cmidrule(lr){2-5} \cmidrule(lr){6-9}
& 25 & 50 & 100 & 500 & 25 & 50 & 100 & 500 &\\
\midrule
Panoptic-Lifting~\cite{siddiqui2023panoptic}
& 73.2 & 69.9 & 64.3 & 51.0
& 65.5 & 71.0 & 61.8 & 49.0 
& 63.2\\
Contrastive-Lift~\cite{bhalgat2023contrastive} 
& 78.9 & 75.8 & 69.1 & \underline{55.0}
& \underline{76.5} & 75.5 & 68.7 & 52.5 
& 69.0\\
OmniSeg3D-GS~\cite{ying2024omniseg3d} 
& 80.1 & 72.4 & 61.4 & 46.8
& 74.9 & \textbf{79.6} & 63.9 & 48.5 
& 66.0\\
Unified-Lift~\citep{zhu2025rethinking}
& 79.1 & 72.2 & 65.9 & 53.9
& \textbf{77.0} & \underline{78.9} & 70.7 & 54.1 
& 69.0\\
UniC-Lift~\citep{dhiman2026unic}
& \textbf{86.0} & \underline{79.1} & \underline{70.8} & \textbf{57.4}
& \underline{76.5} & 72.3 & \underline{73.0} & \underline{56.7} 
 &\underline{71.5}\\ 
\textbf{GAIN-GS (Ours)} 
& \underline{85.7} & \textbf{88.1} & \textbf{81.1} & 52.6
& 75.4 & 77.9 & \textbf{81.3} & \textbf{57.5} & \textbf{75.0} \\
\bottomrule
\end{tabular}
\caption{
\textbf{Panoptic segmentation on the Messy Rooms dataset.} Following the protocol of Contrastive-Lift~\cite{bhalgat2023contrastive}, we report $\mathrm{PQ}^{\mathrm{scene}}$ (\%) on the \emph{Old Room} and \emph{Large Corridor} environments with 25, 50, 100, and 500 objects. The mean is computed over all eight environment--object-count
settings. The best and second-best results in each column are shown in \textbf{bold} and \underline{underlined}, respectively.
}
\label{tab:mos_full}
\end{table*}

\section{Additional Experimental Results}
\label{sec:supp_experiments}
\subsection{Baseline Selection and Protocol Compatibility}
\label{sec:supp_protocol}

Evaluation protocols for Gaussian instance segmentation differ in
GT mask granularity, instance matching rules, and whether scores
are computed on rendered masks or directly on primitives, so
numbers reported under one protocol are not directly comparable
across protocols. We therefore adopt the protocol of
SemanticFoam~\cite{sharafeldin2026semantic}, the most recent
method sharing our object-centric mask-lifting setting, and score
every baseline it reports under identical conditions. For datasets
outside its scope, we follow the established panoptic
protocols~\cite{bhalgat2023contrastive, siddiqui2023panoptic}.
Comparison is restricted to methods with publicly available
implementations evaluated under a shared protocol.

BEA-GS~\cite{mazzucchelli2026bea} shares our concern for
non-visible Gaussian support but differs in both mechanism and
evaluation: it modifies Gaussian geometry and opacity from
preassigned labels and evaluates extracted objects through isolated
renders, whereas we freeze the reconstruction, infer categorical
identities for unassigned primitives, and evaluate directly on the
primitive identity field. As its implementation is not publicly
available, a quantitative comparison under our protocol is not
currently feasible; we will add one once an implementation is
released.
\begin{table*}[!t]
\centering
\small
\renewcommand{\arraystretch}{0.9}

% ==================================================
% (a) LERF-Mask
% ==================================================
\setlength{\tabcolsep}{6pt}

\begin{tabular}{@{}l|c|cc|cc|cc@{}}
\toprule
\multirow{2}{*}{Method}
&
\multirow{2}{*}{Mean}
&
\multicolumn{2}{c|}{\textit{figurines}}
&
\multicolumn{2}{c|}{\textit{ramen}}
&
\multicolumn{2}{c}{\textit{teatime}} \\
\cmidrule(lr){3-4}
\cmidrule(lr){5-6}
\cmidrule(lr){7-8}
&
& mIoU$\uparrow$ & mAcc$\uparrow$
& mIoU$\uparrow$ & mAcc$\uparrow$
& mIoU$\uparrow$ & mAcc$\uparrow$ \\
\midrule

GS Grouping~\cite{ye2024gaussian}
& 0.77 / 0.86
& 0.75 & 0.91
& \textbf{0.81} & 0.94
& \underline{0.76} & 0.81 \\

LabelGS~\cite{zhang2025labelgs}
& 0.55 / \underline{0.95}
& 0.60 & \underline{0.94}
& 0.39 & \underline{0.97}
& 0.64 & \underline{0.94} \\

SAGA~\cite{cen2025segment}
& 0.71 / \textbf{0.96}
& \textbf{0.86} & \textbf{0.96}
& 0.54 & \textbf{0.99}
& 0.73 & \textbf{0.97} \\

SemanticFoam~\cite{sharafeldin2026semantic}
& \underline{0.78} / 0.88
& 0.79 & 0.88
& \underline{0.79} & 0.87
& \underline{0.76} & 0.88 \\

\textbf{GAIN-GS (Ours)}
& \textbf{0.81} / 0.90
& 0.84 & 0.93
& 0.76 & 0.85
& \textbf{0.84} & 0.91 \\

\bottomrule
\end{tabular}

\par
\medskip

% ==================================================
% (b) Mip-NeRF360
% ==================================================
\setlength{\tabcolsep}{1.5pt}

\begin{tabular}{@{}l|c|cc|cc|cc|cc|cc@{}}
\toprule
\multirow{2}{*}{Method}
&
\multirow{2}{*}{Mean}
&
\multicolumn{2}{c|}{\textit{garden}}
&
\multicolumn{2}{c|}{\textit{bonsai}}
&
\multicolumn{2}{c|}{\textit{room}}
&
\multicolumn{2}{c|}{\textit{counter}}
&
\multicolumn{2}{c}{\textit{kitchen}} \\
\cmidrule(lr){3-4}
\cmidrule(lr){5-6}
\cmidrule(lr){7-8}
\cmidrule(lr){9-10}
\cmidrule(lr){11-12}
&
& mIoU$\uparrow$ & mAcc$\uparrow$
& mIoU$\uparrow$ & mAcc$\uparrow$
& mIoU$\uparrow$ & mAcc$\uparrow$
& mIoU$\uparrow$ & mAcc$\uparrow$
& mIoU$\uparrow$ & mAcc$\uparrow$ \\
\midrule

GS Grouping~\cite{ye2024gaussian}
& 0.75 / 0.87
& \underline{0.88} & 0.92
& 0.75 & 0.82
& 0.55 & 0.78
& 0.74 & 0.92
& 0.83 & 0.92 \\

LabelGS~\cite{zhang2025labelgs}
& 0.70 / \underline{0.94}
& 0.79 & 0.95
& 0.70 & 0.92
& 0.64 & 0.93
& 0.55 & 0.93
& 0.82 & \underline{0.96} \\

SAGA~\cite{cen2025segment}
& 0.81 / \textbf{0.97}
& 0.78 & \underline{0.94}
& 0.70 & \textbf{0.97}
& 0.80 & \textbf{0.99}
& \textbf{0.81} & \textbf{0.96}
& \textbf{0.95} & \textbf{0.99} \\

SemanticFoam~\cite{sharafeldin2026semantic}
& 0.82 / \underline{0.94}
& \textbf{0.94} & \textbf{0.96}
& \textbf{0.90} & \underline{0.94}
& 0.63 & 0.95
& 0.75 & 0.91
& 0.90 & 0.94 \\

\textbf{GAIN-GS (Ours)}
& \textbf{0.85} / 0.93
& 0.81 & 0.86
& \textbf{0.90} & 0.93
& \textbf{0.87} & \underline{0.97}
& \underline{0.78} & \underline{0.95}
& \underline{0.92} & 0.95 \\

\bottomrule
\end{tabular}

\caption{
Object-centric segmentation results on
\textbf{(a)} LERF-Mask and \textbf{(b)} Mip-NeRF360.
We report mIoU and mAcc for each scene, together with their averages
across the scenes in each dataset.
The best and second-best results are shown in \textbf{bold} and
\underline{underlined}, respectively.
}
\label{table:object_centric_full_results}
\end{table*}

\subsection{Extended Quantitative Comparisons}
\paragraph{Object-centric segmentation.}
Table~\ref{table:object_centric_full_results} reports the complete per-scene breakdown on LERF-Mask and Mip-NeRF360. Our method achieves the best mean mIoU on both datasets, $0.81$ on LERF-Mask
and $0.85$ on Mip-NeRF360, surpassing the strongest baseline, SemanticFoam, by $0.03$ on each. It ranks first or second in mIoU in six of the eight scenes, including the best score on \textit{teatime} ($0.84$), \textit{bonsai} ($0.90$), and \textit{room} ($0.87$), where the margin over the next best method reaches $0.07$ on \textit{room}. For mAcc, SAGA reports the highest values, but as discussed in the main paper, its mAcc advantage coincides with matching $3.02$ IDs per object on average; mAcc does not penalize predictions that leak outside the ground-truth region, so heavy over-segmentation inflates it, whereas mIoU penalizes such fragmentation. 
Our method instead maintains competitive mAcc ($0.90$ and $0.93$) while achieving the highest mIoU, indicating
accurate object coverage without fragmenting instances. 
Although no method dominates every scene, ours is the only one that ranks first in mean mIoU on both datasets.
\paragraph{Panoptic segmentation.}
Table~\ref{tab:mos_full} reports the complete $\mathrm{PQ}^{\mathrm{scene}}$ breakdown on Messy Rooms across two environments and four object counts. Our method achieves the highest overall mean of $75.0$, outperforming the previous best method, UniC-Lift, by $3.5$ points. It ranks first in four of the eight settings and is particularly strong in the 100-object scenes, exceeding the best competing result by $10.3$ points in Old Room ($81.1$ vs.\ $70.8$) and by $8.3$ points in Large Corridor
($81.3$ vs.\ $73.0$). Our method also obtains the best result in the 500-object Large Corridor setting. Although no method dominates every individual configuration, the highest aggregate score demonstrates that our approach maintains strong panoptic segmentation performance across different scene layouts and object counts.

\paragraph{3D Gaussian-level evaluation.}
Table~\ref{tab:replica_3d_per_scene} reports the complete scene-wise evaluation over all Gaussian primitives in Replica.
Our method achieves the best mean under all four metrics, reaching $0.961$ Acc, $0.825$ mIoU, $77.0$ PQ, and
$0.207$\,m Chamfer distance. Compared with the strongest competing mean, this corresponds to improvements of $0.015$ Acc, $0.011$ mIoU, and $3.5$ PQ over Gaussian Grouping, together with a $0.030$\,m reduction in Chamfer distance relative to SemanticFoam.

Most notably, our method attains the highest PQ in every one of the seven scenes. Because PQ jointly reflects instance recognition and segmentation quality, this consistent advantage shows that the aggregate gain is not driven by only a small subset of scenes. Our method also ranks first in five of seven scenes for both Acc and mIoU, and in four of seven scenes for Chamfer distance. Although individual baselines remain stronger on isolated scene--metric pairs, ours is the only method that achieves the best mean across both label-based and geometric measures. These results indicate that our recovered identities are both globally consistent across Gaussian primitives and geometrically coherent at the instance level.

\paragraph{Sparse-view robustness.}
Table~\ref{tab:lerf_sparse} evaluates object-centric segmentation when the views available for instance lifting are reduced by
approximately half. Our method achieves the highest mean mIoU and mAcc, reaching $0.80$ and $0.91$, respectively, and outperforming the strongest competing result by $0.03$ on both metrics. It also obtains the highest mIoU in all three scenes, improving over the best competing method by $0.03$ on \emph{Figurines}, $0.06$ on \emph{Ramen}, and $0.01$ on \emph{Teatime}.

The \emph{Ramen} scene particularly highlights the distinction between object coverage and accurate region agreement.
Gaussian Grouping achieves a higher mAcc than ours ($0.95$ vs.\ $0.89$), but its mIoU is substantially lower
($0.54$ vs.\ $0.77$). Thus, its high coverage does not translate into an equally accurate object extent, whereas our method maintains a stronger balance between coverage and overlap quality. Overall, these results demonstrate that our Gaussian-guided identity alignment remains robust when multi-view mask evidence and cross-view overlap are substantially reduced.

\subsection{Ablation Studies}
\paragraph{Geometry-guided correspondence.}
Table~\ref{tab:geometry_correspondence_ablation} separately examines the Gaussian selection rule and the size of the selected
surface shell. At the same $K=7$, replacing median-depth anchoring with contribution-based selection reduces mean mIoU from $0.841$ to $0.784$ and mean $\mathrm{PQ}^{\mathrm{scene}}$ from $75.0$ to $71.4$. Because both variants use the same blending weights during evidence accumulation, this degradation isolates the effect of the correspondence itself rather than the vote weighting. Contribution-based selection can admit Gaussians that contribute strongly to image formation but do not lie near the observed surface, whereas median-depth anchoring restricts mask evidence to a geometrically localized surface shell.

In contrast, the method is relatively insensitive to moderate changes in the shell size. Using $K=5$ decreases mIoU and $\mathrm{PQ}^{\mathrm{scene}}$ by only $0.013$ and $0.7$, respectively, while increasing the shell to $K=10$ lowers mIoU by $0.027$ without a meaningful gain in $\mathrm{PQ}^{\mathrm{scene}}$. A shell that is too narrow may omit useful surface support, whereas a wider shell can introduce Gaussians farther from the observed surface. We therefore use $K=7$, which provides the best overall balance, throughout all experiments.
\begin{table}[!t]
\centering
\small
\setlength{\tabcolsep}{5pt}
\begin{tabular}{@{}l|cc@{}}
\toprule
\multirow{2}{*}{Variant}
& LERF/ MipNeRF360
& Messy Rooms \\
& mIoU$\uparrow$
& PQ$^\text{scene}\uparrow$ \\
\midrule

\multicolumn{3}{l}{\emph{Correspondence rule} ($K{=}7$)} \\
\midrule
Median-depth surface 
& \textbf{0.841}
& \textbf{75.0} \\
Contribution-based
& 0.784 ($-0.057$)
& 71.4 ($-3.6$) \\

\midrule
\multicolumn{3}{l}{\emph{Surface-shell size} (median-depth)} \\
\midrule
$K{=}5$
& 0.828 ($-0.013$)
& 74.3 ($-0.7$) \\
$K{=}7$ (default)
& \textbf{0.841}
& \textbf{75.0} \\
$K{=}10$
& 0.814 ($-0.027$)
& 74.6 ($-0.4$) \\

\bottomrule
\end{tabular}
\caption{
\textbf{Ablation study on the geometry-guided correspondence rule and surface-shell size.}
Performance differences relative to the default configuration are shown in parentheses.}
\label{tab:geometry_correspondence_ablation}
\end{table}

\begin{table}[t]
\centering
\small
\setlength{\tabcolsep}{3.5pt}
\begin{tabular}{l|cccc}
\toprule
Dataset & $T{=}3$ & $T{=}5$ & $T{=}7$ & $T{=}10$ \\
\midrule
LERF/MipNeRF360 (mIoU$\uparrow$)
 & 0.819 & 0.826 & \textbf{0.841} & 0.813 \\
Messy Rooms ($\mathrm{PQ}^{\mathrm{scene}}\uparrow$)
 & 74.2 & 74.5 & \textbf{75.0} & 74.7 \\
\bottomrule
\end{tabular}
\caption{\textbf{Sensitivity to the number of lifting epochs $T$.}
Mean mIoU over all eight LERF/MipNeRF360 scenes and mean
$\mathrm{PQ}^{\mathrm{scene}}$ on Messy Rooms. We use $T{=}7$ in all
experiments.}
\label{tab:iters_ablation}
\end{table}

\paragraph{Number of lifting epochs.}
Table~\ref{tab:iters_ablation} varies the number of
propagation--accumulation epochs $T$. Performance improves
monotonically up to $T{=}7$, reaching $0.841$ mIoU on
LERF/MipNeRF360 and $75.0$ $\mathrm{PQ}^{\mathrm{scene}}$ on Messy Rooms,
as additional epochs allow mask identities aligned in earlier
epochs to accumulate further cross-view evidence. Extending to
$T{=}10$ brings no additional benefit and slightly degrades mIoU
($-0.028$) on LERF/MipNeRF360: once the identity space has
stabilized, further epochs mainly re-commit borderline Gaussians
whose evidence remains ambiguous, without contributing new
alignment. The overall variation across $T\in\{3,\dots,10\}$ is
nevertheless small ($\le 0.028$ mIoU and $\le 0.8$
$\mathrm{PQ}^{\mathrm{scene}}$), indicating that the lifting stage
converges quickly and is not sensitive to the exact epoch count.
We use $T{=}7$ in all experiments.

\begin{table}[t]
\centering
\small
\setlength{\tabcolsep}{4pt}
\begin{tabular}{l|cccc}
\toprule
$\tau_H$ & Acc$\uparrow$ & mIoU$\uparrow$ & PQ$\uparrow$ & CD (m)$\downarrow$ \\
\midrule
0.5 (default) & \textbf{0.961} & \textbf{0.825} & \textbf{77.0} & 0.207 \\
0.7 & \textbf{0.961} & 0.824 & 76.9 & \textbf{0.200} \\
1.0 (no gate) & 0.960 & 0.818 & 76.5 & 0.217 \\
\bottomrule
\end{tabular}
\caption{\textbf{Ablation on the entropy threshold $\tau_H$
(Replica, 7-scene mean).} $\tau_H{=}1.0$ disables the gate
entirely, admitting every committed label as a seed. Filtering
ambiguous evidence improves all metrics, and
performance is stable across the filtered settings, indicating
$\tau_H$ is not a sensitive hyperparameter.}
\label{tab:entropy_ablation}
\end{table}

\paragraph{Entropy-based seed selection.}
Table~\ref{tab:entropy_ablation} varies the entropy threshold
$\tau_H$ that gates which lifted labels become completion seeds.
Disabling the gate ($\tau_H{=}1.0$), i.e., accepting every
committed label as a seed regardless of the agreement of its
multi-view evidence, consistently degrades all four metrics.
Between the filtered settings, $\tau_H{=}0.5$ and $\tau_H{=}0.7$
differ by at most $0.001$ mIoU, so the method is insensitive to
the exact threshold: what matters is that clearly ambiguous seeds
are removed, not where precisely the cut is placed. This supports
the precision-first design of Sec.~\ref{method:completion} of the main paper --- a
smaller but cleaner seed set trains a better geometry-to-identity
prior than a larger, noisier one --- and we use $\tau_H{=}0.5$
throughout.

\begin{table}[t]
\centering
\small
\setlength{\tabcolsep}{3pt}
\begin{tabular}{l|cccc}
\toprule
Completion strategy & Acc$\uparrow$ & mIoU$\uparrow$ & PQ$\uparrow$ & CD (m)$\downarrow$ \\
\midrule
No completion            & 0.724 & 0.584 & 54.4 & 0.209 \\
Raw-evidence argmax      & 0.704 & 0.449 & 41.6 & 0.416 \\
\midrule
Weighted $k$-NN ($k{=}10$) & 0.959 & 0.817 & 76.0 & 0.210 \\
Linear (PE(XYZ) $\oplus$ DC) & 0.956 & 0.808 & 75.3 & 0.210 \\
MLP (PE(XYZ) $\oplus$ DC, ours) & \textbf{0.961} & \textbf{0.825} & \textbf{77.0} & \textbf{0.207} \\
\bottomrule
\end{tabular}
\caption{\textbf{Ablation on the completion model (Replica,
7-scene mean).} All strategies receive the identical frozen
Gaussian cloud, seed set, and query set. Strategies that do not
draw on seed geometry (top block) leave query identities missing
or wrong, whereas every seed-geometry-based strategy (bottom
block) recovers them, and our MLP attains the best scores on all
four metrics.}
\label{tab:completion_ablation}
\end{table}

\paragraph{In-scene identity completion.}
Beyond the binary with/without comparison of Tab.~\ref{tab:replica_ablation} in the main
paper, Table~\ref{tab:completion_ablation} compares our
seed-supervised classifier against alternative completion
strategies. Strategies that do not draw on seed geometry fail:
leaving queries unassigned caps Acc at 0.724, and committing them
by the argmax of their raw, sub-threshold evidence is worse still,
yielding the lowest mIoU --- weak evidence, if forced, places Gaussians on the wrong instances. Every strategy that instead predicts query identities from the seed geometry recovers Acc above 0.95 and mIoU above 0.80, supporting our formulation of identity completion as a geometry-to-identity regression. Among these, our MLP attains the
best scores on all four metrics --- by 0.008 mIoU over weighted
$k$-NN --- while compressing the seed distribution into a compact
parametric prior ($\approx$0.5M parameters) with constant-memory
inference, whereas $k$-NN prediction retains the full
multi-million-Gaussian seed set and performs a neighbor search per
query. The gap between the linear model and the MLP (0.808 vs.\
0.825 mIoU) further shows that a modest amount of nonlinearity on
top of the Fourier-encoded position yields a measurable benefit.

\subsection{Extended Qualitative Comparisons}
\paragraph{Object-centric Segmentation.}
Fig.~\ref{fig:quali_seg_supp_ver1}, ~\ref{fig:quali_seg_supp_ver2}, and ~\ref{fig:quali_seg_supp_ver3} provide additional segmentation comparisons on LERF-Masked~\cite{kerr2023lerf} and MipNeRF360~\cite{barron2022mip} against Gaussian Grouping~\cite{ye2024gaussian}, SAGA~\cite{cen2025segment}, and SemanticFoam~\cite{sharafeldin2026semantic}, with novel-view renderings of the predicted instance maps and close-ups of challenging regions. The failure modes identified in Sec.~\ref{sec:qual_results_fig} recur consistently across scenes. The baselines fragment a single object into multiple identities (the chair and the sheep figurine in Fig.~\ref{fig:quali_seg_supp_ver1}; the glass in Fig.~\ref{fig:quali_seg_supp_ver2}) or bleed a single identity across object boundaries into the background, reflecting the blurred boundaries and fragmented instance IDs induced by feature blending and post-hoc clustering (C2). They also leave scattered speckles of spurious identities over textureless regions such as tabletops and floors, where blending weights spread supervision to primitives that no mask evidence supports (C1).

Our method maintains sharp boundaries and a single coherent identity per object in these regions. Two cases are particularly illustrative. For the transparent glass in Fig.~\ref{fig:quali_seg_supp_ver2}, the baselines assign a separate identity to the shadow cast by the glass, treating it as an independent object instance, whereas our median-depth surface anchor associates the mask evidence with Gaussians near the observed surface, yielding a clean and complete identity. Notably, in the woven-mat scene of Fig.~\ref{fig:quali_seg_supp_ver3}, SemanticFoam scatters isolated mislabeled primitives across the mat while our labeling remains uniform, showing that per-Gaussian evidence accumulation suppresses exactly the speckle noise that rendered feature supervision tolerates.

\paragraph{Panoptic segmentation on Messy Rooms.}
Figs.~\ref{fig:quali_seg_supp_ver4} and~\ref{fig:quali_seg_supp_ver5} compare against Unified-Lift~\cite{zhu2025rethinking} and Contrastive-Lift~\cite{bhalgat2023contrastive} on the Messy Rooms dataset~\cite{bhalgat2023contrastive}, which the main paper evaluates only quantitatively (Tab.~\ref{table:mos}). We show \textit{large corridor} and \textit{old room} at increasing object counts of 25, 50, and 100 instances per scene. As the number of instances grows, the two baselines fail in complementary ways. Contrastive-Lift suffers from severe over-merging, collapsing several nearby objects into a shared identity as the separability of its contrastive embedding degrades when instances multiply. Unified-Lift exhibits the opposite failure: a single object is split across multiple identities, and its clustering breaks down most visibly at object boundaries, where thin, line-like bands of fragmented identities trace the contours between adjacent instances. Both failures originate from recovering the instance space by clustering a continuous embedding, precisely the error source our discrete formulation removes (C2). Our identity space expands dynamically as new raw regions are registered during Gaussian-guided ID propagation, so the labeling quality remains stable from 25 to 100 objects. Individual instances in dense piles retain distinct, view-consistent identities with clean boundaries, and background surfaces stay uniformly labeled. This qualitative stability under growing scene complexity corroborates the quantitative margins in Tab.~\ref{table:mos} and indicates that our method remains effective under many objects and substantial occlusion.

\paragraph{Per-Gaussian segmentation.} Fig.~\ref{fig:quali_seg_supp_ver6} visualizes the instance identity assigned to every Gaussian as a colored point cloud, comparing against Gaussian Grouping~\shortcite{ye2024gaussian}, SAGA~\shortcite{cen2025segment}, and SemanticFoam~\shortcite{sharafeldin2026semantic}. This visualization inspects the identity field directly in 3D, the very quantity that rendered masks conceal (see Fig.~\ref{fig:limit2d} of the main paper). The contrast with the rendered comparisons in Figs.~\ref{fig:quali_seg_supp_ver1}--\ref{fig:quali_seg_supp_ver3} is immediate: methods that appear competitive in image space carry substantial noise in their underlying identity fields. Gaussian Grouping scatters mislabeled and unassigned primitives throughout the scene, visible as dense speckles of conflicting identities even on flat, unambiguous surfaces such as walls and tabletops. SAGA fragments objects into multiple interleaved identities, and SemanticFoam leaves large contiguous regions incorrectly merged into a single label, including primitives far from the object they are assigned to. These errors persist because rendered supervision constrains only the alpha-composited result: a Gaussian may carry an arbitrary identity as long as its photometric contribution is outweighed by its neighbors (C1). Our labeling is markedly cleaner, assigning spatially coherent, single identities per object with little stray noise, as every identity is either committed from agreeing multi-view evidence or predicted by the in-scene classifier from the scene geometry. This is the property that ultimately matters for interaction: the artifacts in Figs.~\ref{fig:quali_seg_app_ver1} and~\ref{fig:quali_seg_app_ver2} after object removal are exactly these hidden per-Gaussian errors made visible.

\paragraph{Downstream Applications.}
Complete per-Gaussian labels, including for occluded and interior
Gaussians, enable coherent object-level interaction with the
reconstructed scene.
Figs.~\ref{fig:quali_seg_app_ver1}--\ref{fig:quali_seg_app_ver4}
extend the application comparison of Sec.~\ref{sec:applications} of the main paper
beyond the object-centric datasets:
Figs.~\ref{fig:quali_seg_app_ver1} and~\ref{fig:quali_seg_app_ver2}
show additional objects from LERF-Masked~\cite{kerr2023lerf} and
MipNeRF360~\cite{barron2022mip}, while
Figs.~\ref{fig:quali_seg_app_ver3} and~\ref{fig:quali_seg_app_ver4}
extend the comparison to the cluttered multi-object scenes of
Messy Rooms~\cite{bhalgat2023contrastive} and the annotated indoor
scenes of Replica~\cite{straub2019replica}. For each example, the
top row shows the extracted object and the bottom row shows the
scene that remains after removal, with residual artifacts
highlighted in red.

Across all four datasets, the same failure signatures of the 2D-centric baselines recur. Gaussian Grouping carries floaters along with the extracted object (the coffee mug and rabbit doll in Fig.~\ref{fig:quali_seg_app_ver1}; the speaker and excavator in Fig.~\ref{fig:quali_seg_app_ver2}), since visibility-biased lifting (C1) assigns the object identity to photometrically contributing but geometrically unrelated primitives. SAGA and SemanticFoam instead lose parts of the object or leave fragments behind in the scene, reflecting the under-segmentation and fragmented instance IDs induced by feature blending and post-hoc clustering (C2). In several cases the remaining scene exposes the consequence directly: after removal, residue of the object persists where it stood, or holes appear in surfaces the object never occupied.

Our extractions are solid and the scenes they leave behind show little residue. This is a direct consequence of identity completion: because occluded and interior query Gaussians receive the same instance identity as the visible seed Gaussians enclosing them, the entire object is removed as a single coherent unit, and no unlabeled interior primitives are left behind to appear as artifacts once the object is manipulated.

\section{Limitations}
\label{sec:supp_limitations}
\paragraph{Dependence on 2D mask quality.}
Our framework inherits the quality of its 2D mask evidence. We
obtain masks with SAM~\cite{kirillov2023segment}, and while
evidence accumulation suppresses the unreliability of any single
view, an object that is consistently mis-segmented or missed
across most views yields no reliable seed Gaussians --- and
identity completion cannot recover an instance that has no seeds
at all. Improving robustness to systematically erroneous mask
evidence is left for future work.

\paragraph{Surface-anchor stability.}
The median-depth surface anchor assumes that rendered depth
provides a meaningful surface estimate. For thin structures,
transparent or highly reflective objects, and severely
under-reconstructed regions, the median depth becomes unstable,
and the surface shell $\Omega_v(p)$ may anchor mask evidence to
incorrect primitives. In practice the entropy gate demotes such
Gaussians to queries, so errors are contained rather than
committed, but this shifts the burden to the completion stage in
exactly the regions where geometry is least reliable.

\paragraph{Spatial-coherence assumption.}
Our in-scene identity completion relies on the geometric principle
that an object forms a spatially coherent region bounded by its
own surface. Objects that violate this assumption, such as two
instances in tight contact with interleaved geometry, can receive
locally ambiguous predictions near their interface, since spatial
position alone does not disambiguate them. As completion strictly
preserves seed identities, such ambiguity is confined to weakly
observed contact regions; incorporating relational or learned
per-Gaussian cues beyond raw geometric attributes is a promising
direction.

\begin{figure*}[p]  
  \centering
  \includegraphics[width=0.92\linewidth]{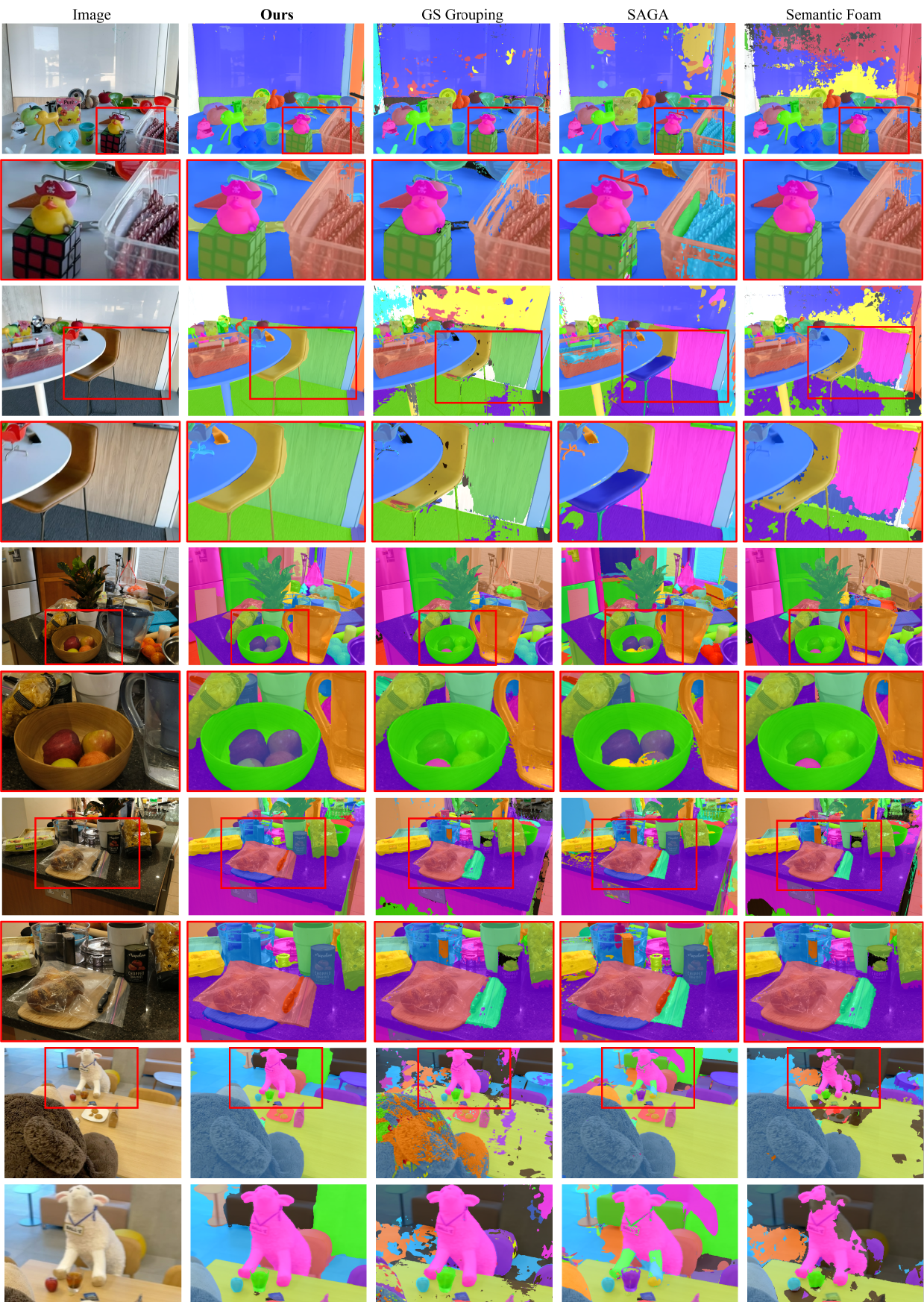}
\caption{\textbf{Segmentation results comparison} against Gaussian Grouping~\shortcite{ye2024gaussian}, SAGA~\shortcite{cen2025segment}, and SemanticFoam~\shortcite{sharafeldin2026semantic}.}  
\label{fig:quali_seg_supp_ver1}
\end{figure*}

\begin{figure*}[p]  
  \centering
  \includegraphics[width=0.92\linewidth]{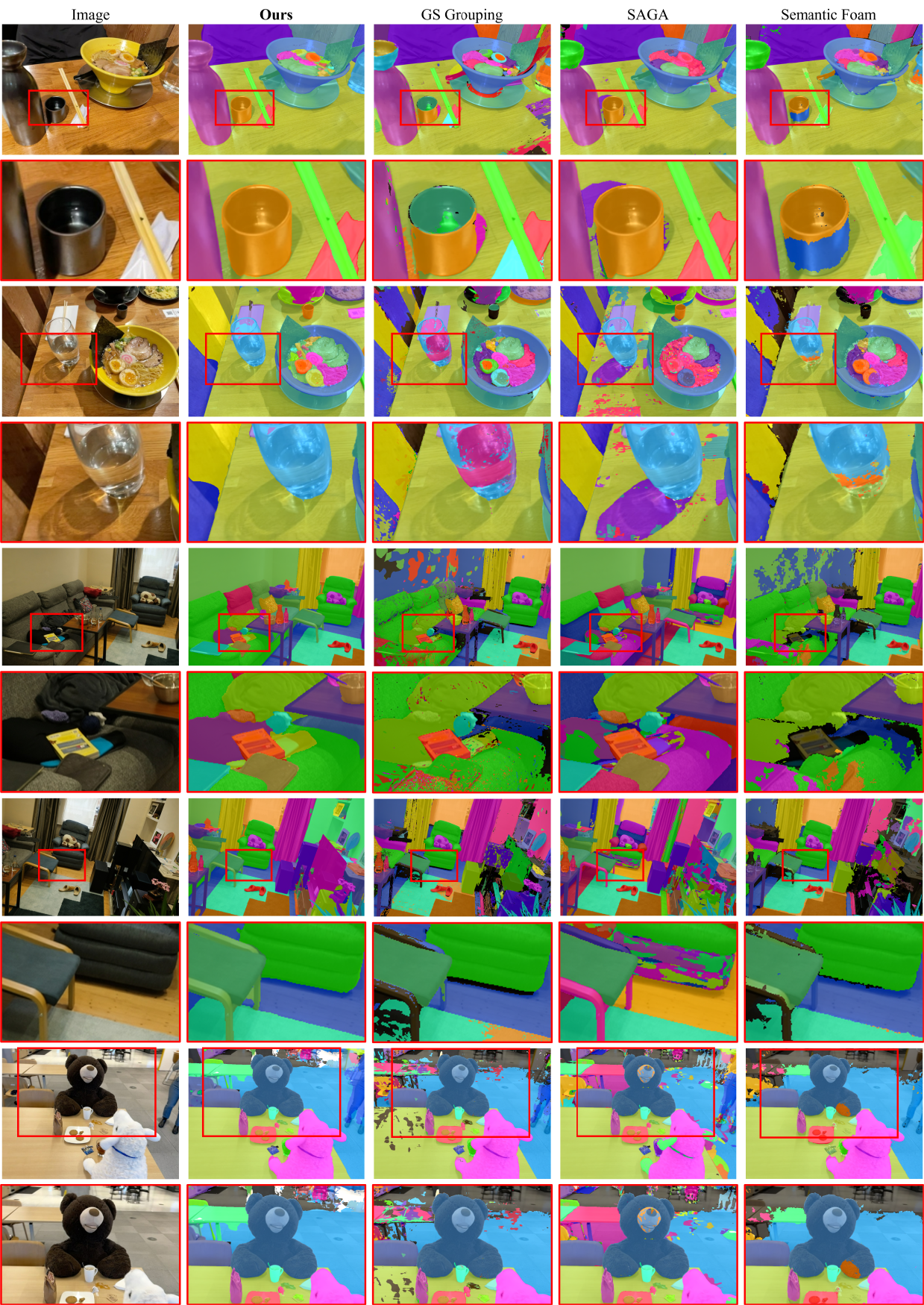}
\caption{\textbf{Segmentation results comparison} against Gaussian Grouping~\shortcite{ye2024gaussian}, SAGA~\shortcite{cen2025segment}, and SemanticFoam~\shortcite{sharafeldin2026semantic}.}  
\label{fig:quali_seg_supp_ver2}
\end{figure*}

\begin{figure*}[t!]
  \centering
  \includegraphics[width=1.0\linewidth]{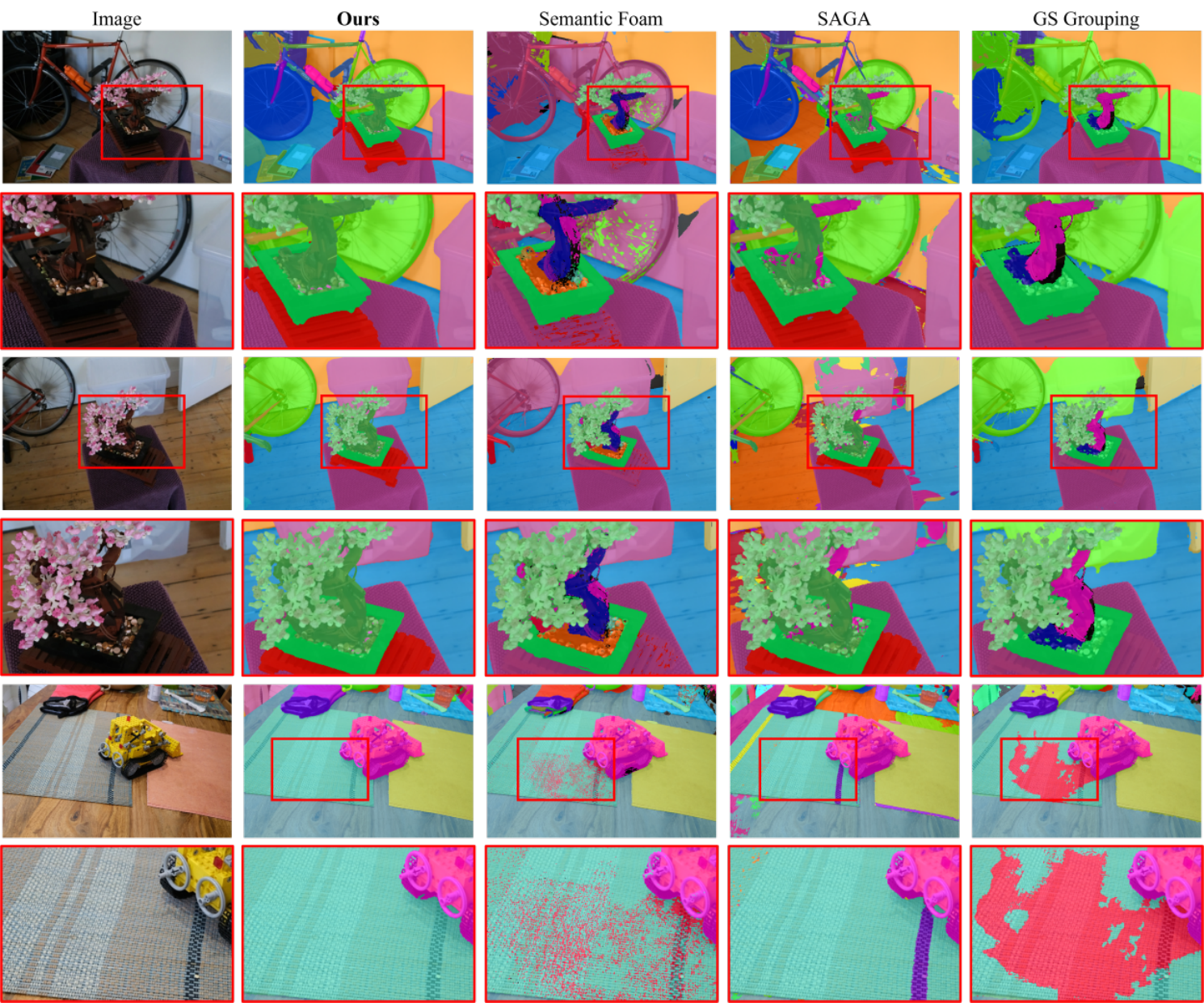}
\caption{\textbf{Segmentation results comparison} against Gaussian Grouping~\shortcite{ye2024gaussian}, SAGA~\shortcite{cen2025segment}, and SemanticFoam~\shortcite{sharafeldin2026semantic}.}  
\label{fig:quali_seg_supp_ver3}
\end{figure*}

\begin{figure*}[t!]
  \centering
  \includegraphics[width=0.8\linewidth]{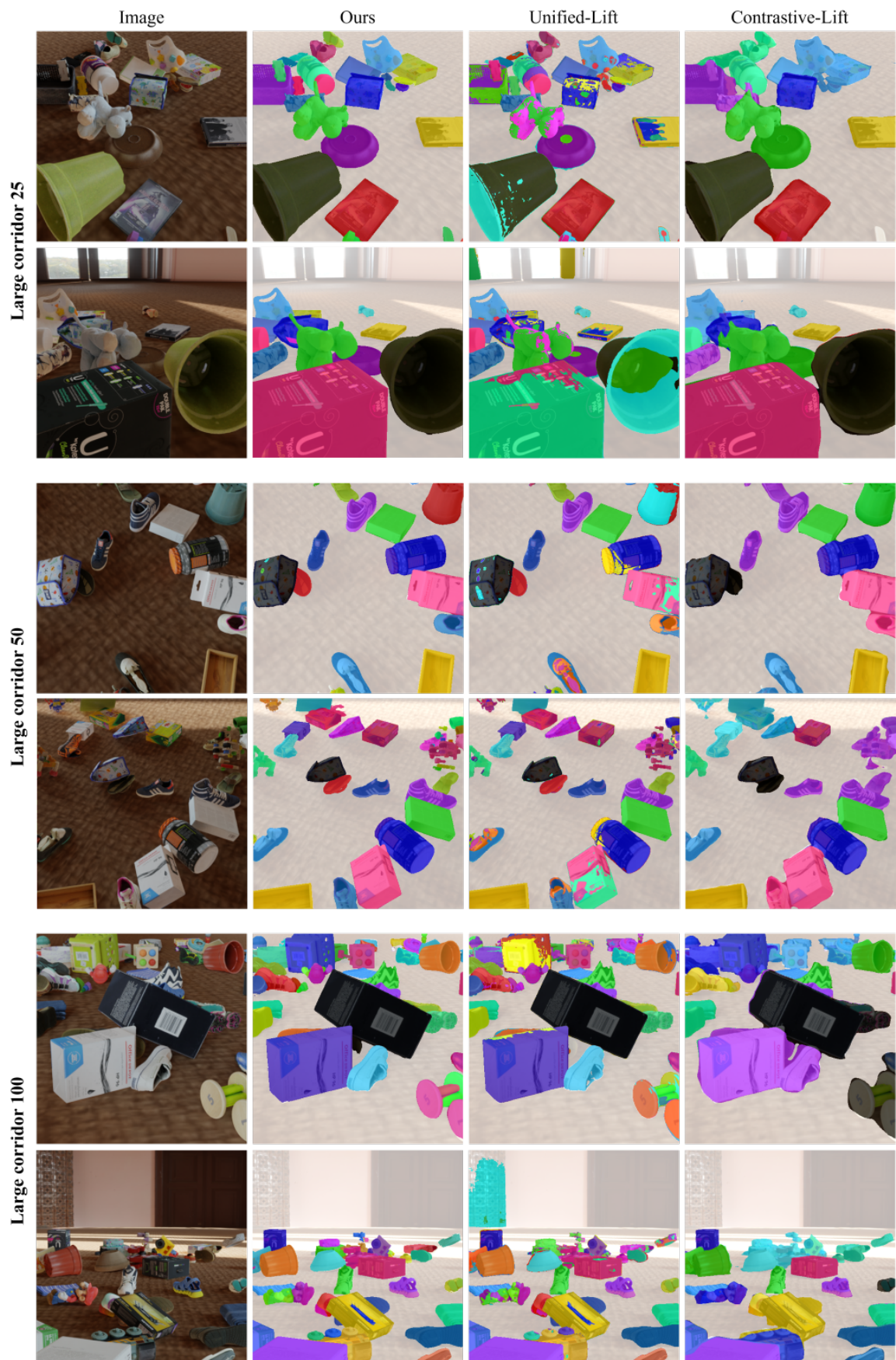}
\caption{\textbf{Segmentation results comparison} on the Messy Rooms against Unified-Lift~\shortcite{zhu2025rethinking} and Contrastive-Lift~\shortcite{bhalgat2023contrastive}.}
\label{fig:quali_seg_supp_ver4}
\end{figure*}

\begin{figure*}[t!]
  \centering
  \includegraphics[width=0.8\linewidth]{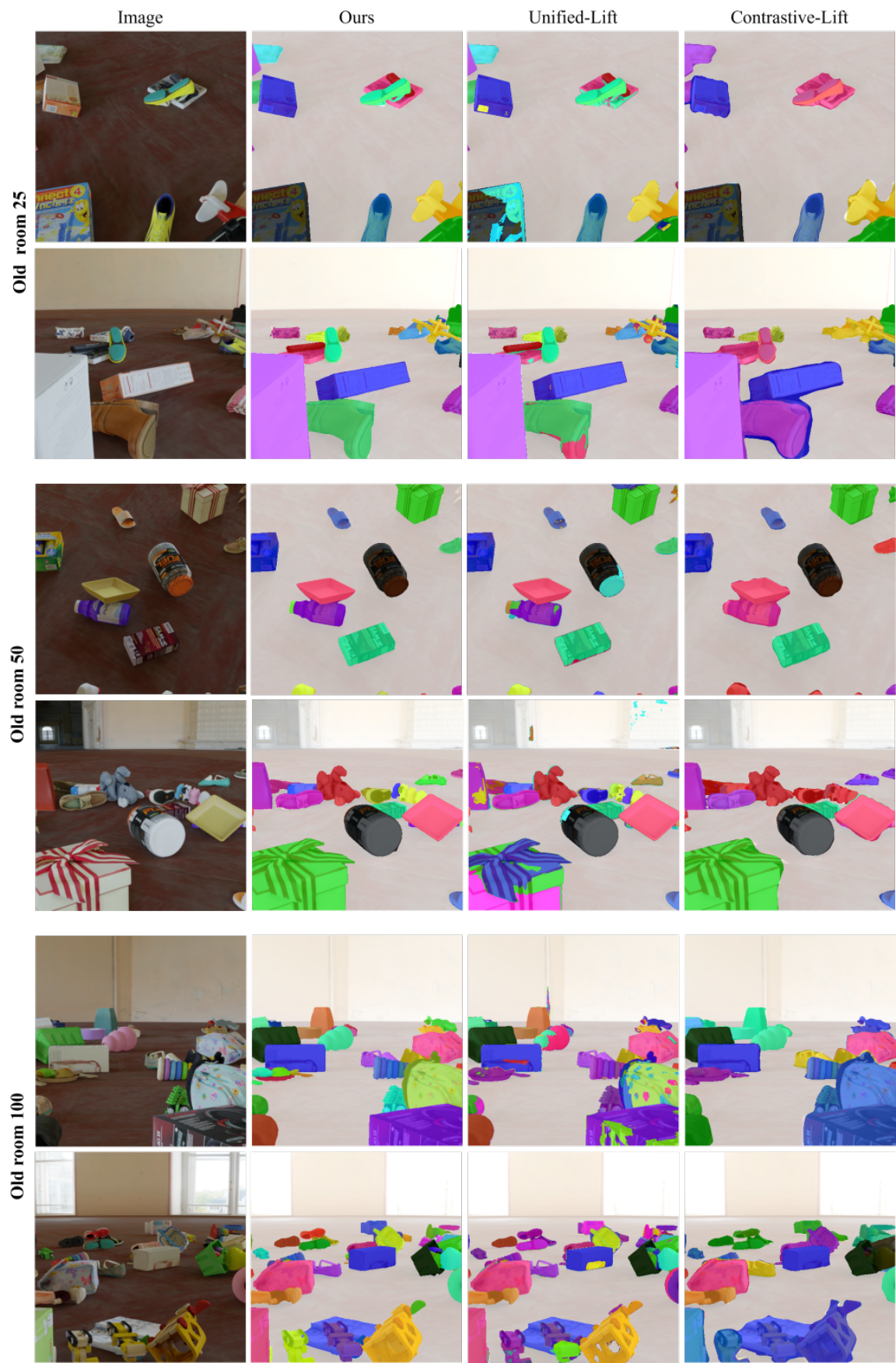}
\caption{\textbf{Segmentation results comparison} on the Messy Rooms against Unified-Lift~\shortcite{zhu2025rethinking} and Contrastive-Lift~\shortcite{bhalgat2023contrastive}.}
\label{fig:quali_seg_supp_ver5}
\end{figure*}

\begin{figure*}[p]  
  \centering
  \includegraphics[width=0.91\linewidth]{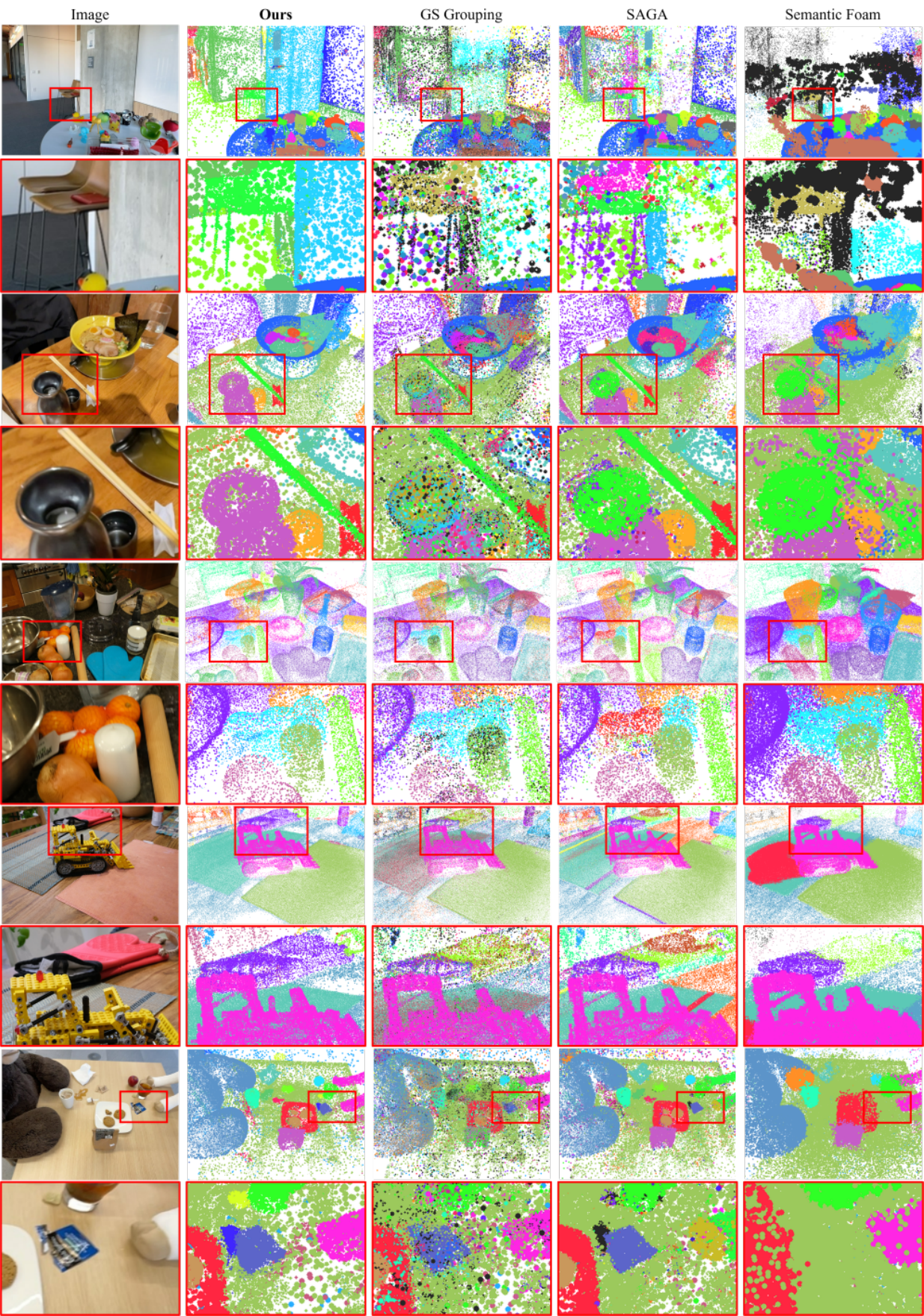}
\caption{\textbf{Per-Gaussian segmentation comparison} against Gaussian Grouping~\shortcite{ye2024gaussian}, SAGA~\shortcite{cen2025segment}, and SemanticFoam~\shortcite{sharafeldin2026semantic}.}  
\label{fig:quali_seg_supp_ver6}
\end{figure*}

\begin{figure*}[t!]
  \centering
  \includegraphics[width=1.0\linewidth]{assets/Figure_appLERFsup.pdf}
\caption{\textbf{Application comparison on LERF dataset} against Gaussian Grouping~\shortcite{ye2024gaussian}, SAGA~\shortcite{cen2025segment}, and SemanticFoam~\shortcite{sharafeldin2026semantic}.}  
\label{fig:quali_seg_app_ver1}
\end{figure*}

\begin{figure*}[t!]
  \centering
  \includegraphics[width=1.0\linewidth]{assets/Figure_appMIPsup.pdf}
\caption{\textbf{Application comparison on MipNERF360 dataset} against Gaussian Grouping~\shortcite{ye2024gaussian}, SAGA~\shortcite{cen2025segment}, and SemanticFoam~\shortcite{sharafeldin2026semantic}.}  
\label{fig:quali_seg_app_ver2}
\end{figure*}

\begin{figure*}[t!]
  \centering
  \includegraphics[width=1.0\linewidth]{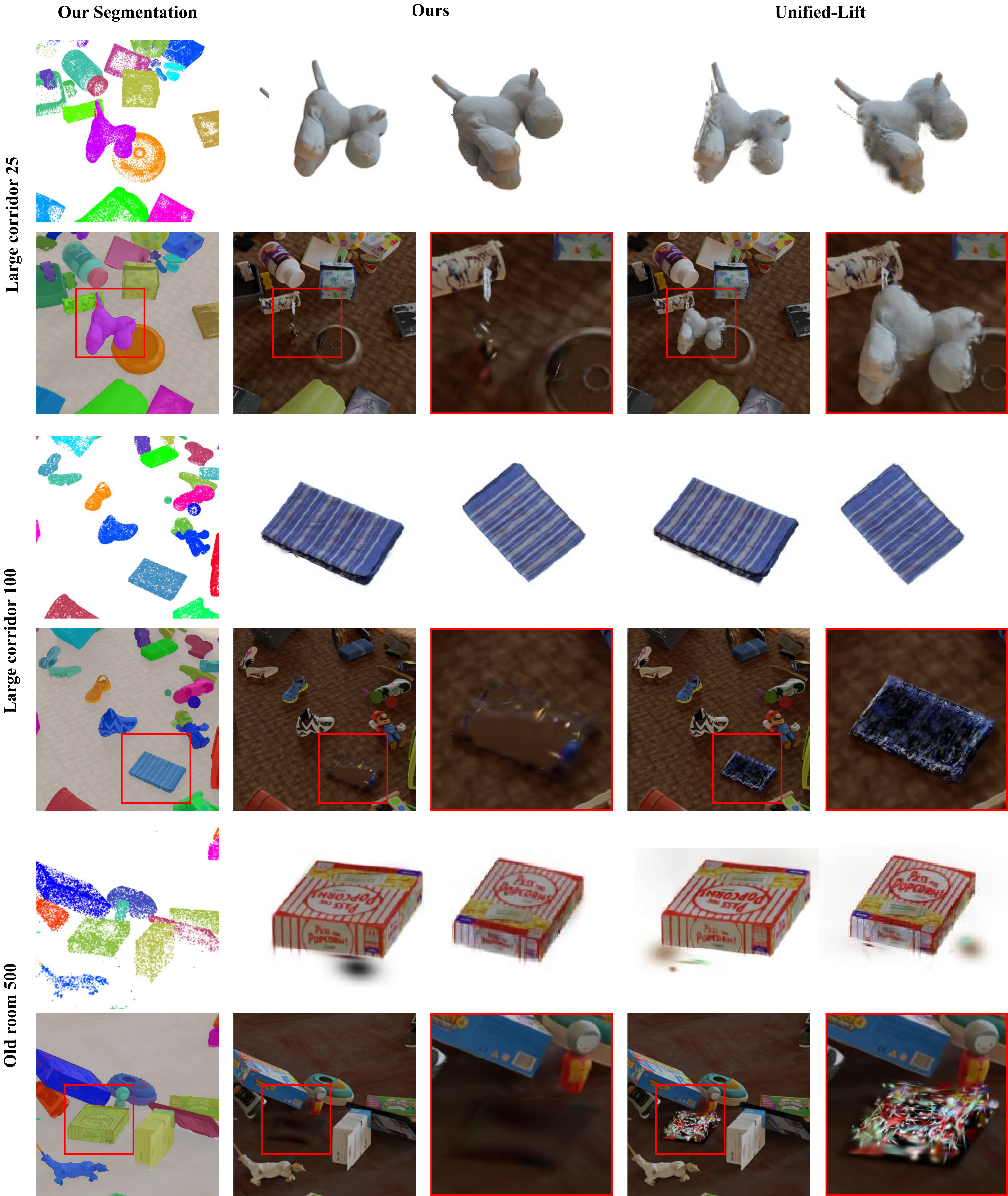}
\caption{\textbf{Application comparison on Messy Rooms dataset} against Unified-Lift~\shortcite{zhu2025rethinking}, with zoomed insets.}  
\label{fig:quali_seg_app_ver3}
\end{figure*}

\begin{figure*}[t!]
  \centering
  \includegraphics[width=1.0\linewidth]{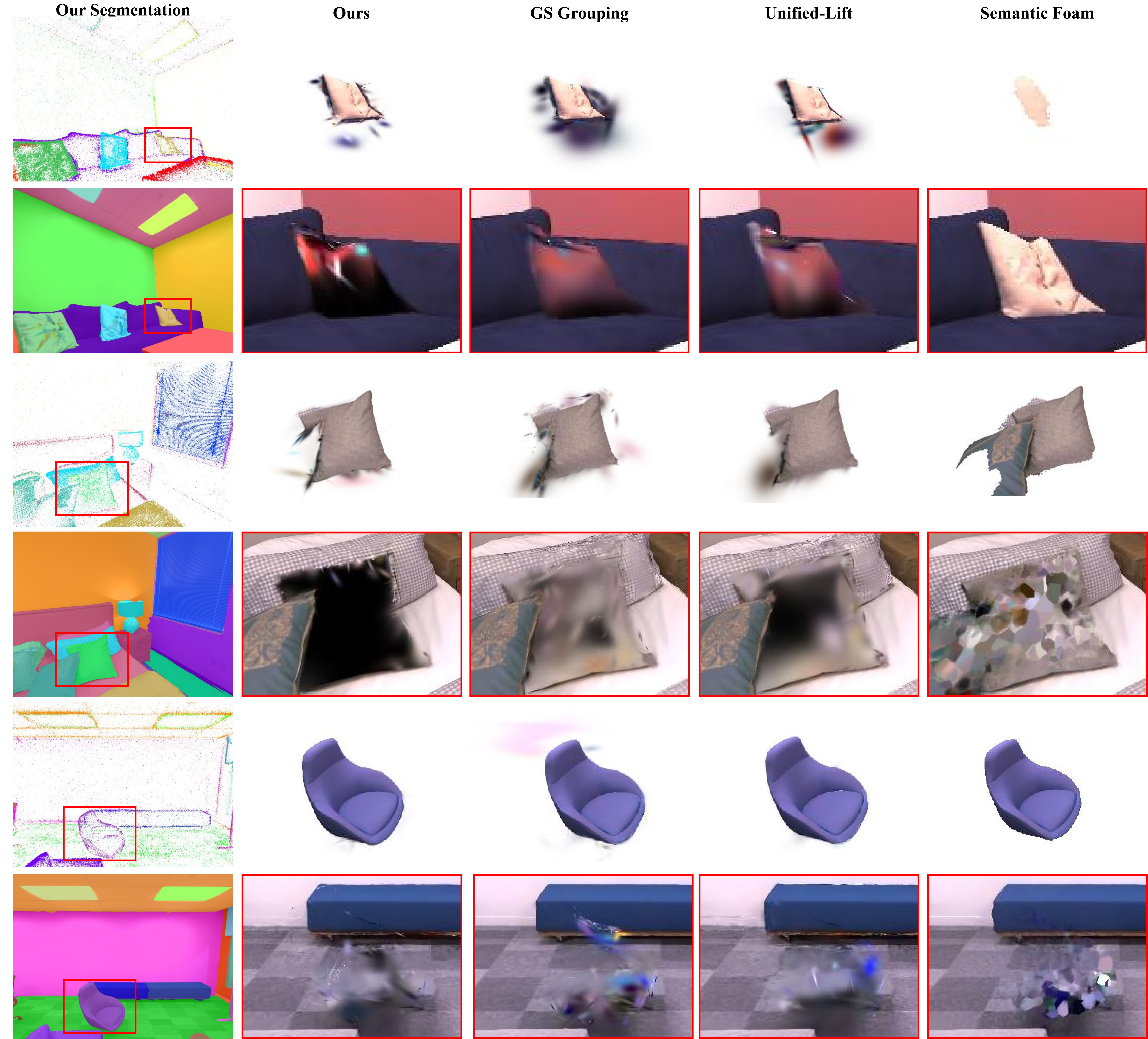}
\caption{\textbf{Application comparison on Replica dataset} against Gaussian Grouping~\shortcite{ye2024gaussian}, Unified-Lift~\shortcite{zhu2025rethinking}, and SemanticFoam~\shortcite{sharafeldin2026semantic}.}  
\label{fig:quali_seg_app_ver4}
\end{figure*}

}

\end{document}